\pdfoutput=1

\documentclass[10pt,twocolumn,letterpaper]{article}

\ifdefined\pdfsuppressptexinfo\pdfsuppressptexinfo=-1\fi

\usepackage[pagenumbers]{cvpr}

\usepackage{cuted}
\usepackage{currfile}
\usepackage{caption}

\newcommand{\methodname}{R2R\xspace}

\usepackage{multirow}
\usepackage{makecell}
\usepackage{booktabs,graphicx}

\usepackage[table]{xcolor}
\definecolor{r2rorange}{HTML}{E05A00}
\definecolor{r2rgrey}{HTML}{5B636E}

\newcommand{\best}[1]{\cellcolor{r2rorange!60}\textbf{#1}}
\newcommand{\second}[1]{\cellcolor{r2rorange!35}#1}
\newcommand{\third}[1]{\cellcolor{r2rorange!15}#1}
\newcommand{\besttext}[1]{\colorbox{r2rorange!60}{\textbf{#1}}}
\newcommand{\secondtext}[1]{\colorbox{r2rorange!35}{#1}}
\newcommand{\thirdtext}[1]{\colorbox{r2rorange!15}{#1}}

\definecolor{cvprblue}{rgb}{0.21,0.49,0.74}
\usepackage[pagebackref,breaklinks,colorlinks,allcolors=cvprblue]{hyperref}

\usepackage{algorithm}
\usepackage{tocloft}
\usepackage{placeins}

\makeatletter
\AtBeginDocument{\immediate\write\@mainaux{\string\@writefile{toc}{\string\setcounter{tocdepth}{-1}}}}
\makeatother

\makeatletter
\renewcommand{\paragraph}{%
  \@startsection{paragraph}{4}%
  {\z@}{1ex \@plus 0.5ex \@minus .2ex}{-1em}%
  {\normalfont\normalsize\bfseries}%
}
\makeatother

\title{Reconstruct to Recognize: Geometric Pretraining as a Foundation for Visual Disambiguation}
\author{Kevin Sheridan \quad Andrea Cohen \quad True Price \quad Akash Bapat \quad Luc Oth\\
Meta Reality Labs\\
{\small \url{https://facebookresearch.github.io/r2r/}}
}

\begin{document}

\twocolumn[{%
  \renewcommand\twocolumn[1][]{#1}%
  \maketitle
  \begin{center}
  \centering
  \includegraphics[width=\linewidth,trim=0 1mm 0 1mm]{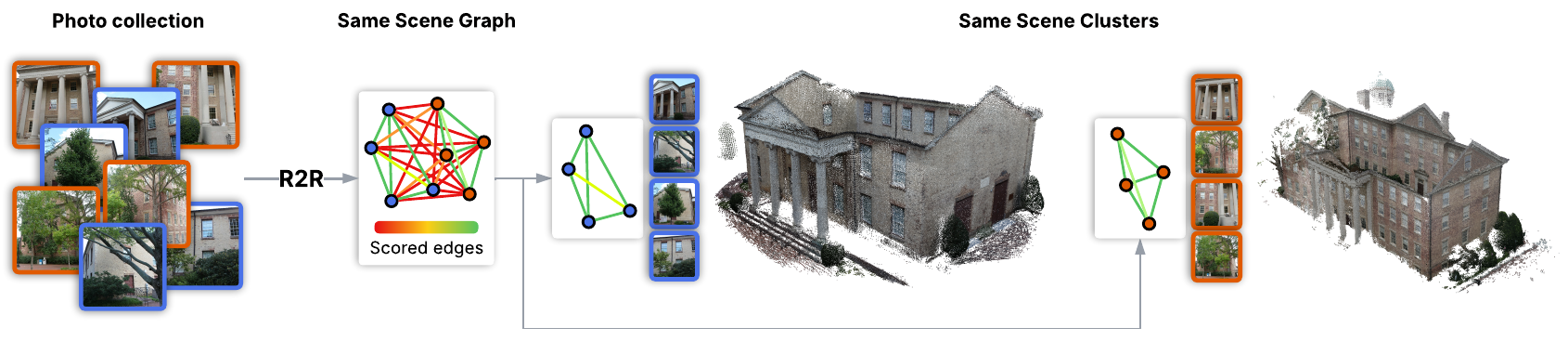}
  \captionof{figure}{
  Reconstruct to Recognize (R2R) allows feed-forward 3D reconstruction models to distinguish which images belong to the same scene.
  These outputs can be fed into scene graph clustering and used for direct 3D reconstruction, with optimizable dense matches.
  }
  \label{fig:teaser}
  \end{center}
}]

\begin{abstract}

Visual disambiguation---differentiating images of similar structures or places---remains a critical challenge in 3D reconstruction from photo collections. Recent works have successfully used geometrically pretrained representations as a foundation for pairwise visual disambiguation. However, their effectiveness for the task remains insufficiently understood.
We introduce \methodname, a method for multi-view visual disambiguation that leverages geometric pretraining at its core. Through data and model scaling ablations, we show that pairwise visual disambiguation performance predictably improves with the pairwise reconstruction performance of the pretrained backbone. We also explore how geometric pretraining impacts out-of-domain generalization for pairwise visual disambiguation and its implications for data efficiency.
We demonstrate the effectiveness of multi-view visual disambiguation for the task of outlier frame rejection, where \methodname is 4x faster while being more precise than the next best method. Additionally, we show that \methodname's built-in multi-view guided matching can be used to improve camera pose estimation AUC at 3° by 28$\%$.

\end{abstract}

\section{Introduction}
\label{sec:intro}

From image search to 3D reconstruction to scene understanding, many computer vision algorithms fundamentally need to recognize whether two images capture the same place and the same content.
The fact that this problem can be challenging is nothing new, and many works (Sec.~\ref{sec:related_work})
have devised ways to handle repetitive elements within the same scene and across datasets.
Existing solutions either tackle the problem for individual image pairs, or they apply multi-view reasoning on fixed image features
or 3D structure
in order to identify false-positive visual correspondences.
Intuitively, considering multiple images gives more opportunities to disambiguate versus considering a pair of images in isolation.
However, learning approaches to date have only considered the two-view case, and the multi-view treatment has been limited to post hoc processing.

From a different direction, feed-forward reconstruction models (FFRMs) like VGGT~\cite{wang2025vggtvisualgeometrygrounded} and its successors \cite{wang2026vggtomega, han2025emergent, depthanything3, wang2025pi} are coming to the forefront of multi-view 3D reconstruction.
Compared to classical Structure-from-Motion (SfM), FFRMs directly apply multi-view reasoning instead of converting image-pair feature correspondences into multi-view constraints.
And unlike SfM, FFRMs can infer scene structure without explicit visual overlap.
Until now, however, FFRMs have not explicitly modeled whether images come from the same scene,
and they provide no signal on whether their outputs may be ambiguous or wrong.

In this paper, we propose a \textit{reconstruct-to-recognize} (\methodname) approach for multi-view visual disambiguation (Sec.~\ref{subsec:multiview-disamb}).
\methodname shows that, given the right pre- and post-training objectives, FFRMs can solve visual disambiguation much more effectively than pairwise methods due to multi-view scene-level reasoning.
Our method works with hundreds of images, and the multi-view setting yields stronger confidence margins between scenes and against distractor images.
We show in our experiments that \methodname is more effective than bespoke two-view networks trained on the same data for same-scene image clustering, even with only image pairs at test time.
At the same time, we show that \methodname improves on pose accuracy prediction for FFRMs via dense correspondence prediction followed by bundle adjustment.

R2R introduces several technical contributions.
First, we extend the VGGT-$\Omega$~\cite{wang2026vggtomega} architecture and add a \textit{same-scene classifier} and a \textit{multi-view dense matching head}.
Different from previous view-overlap formulations~\cite{cai2023doppelgangers}, the same-scene score predicts whether an image is visually connected to the reference image by a chain of overlapping imagery.
Pretraining for dense matching further improves this disambiguation and enables later refinement of scene geometry.

Second, we demonstrate how \methodname's same-scene score can be post-trained with high data efficiency while demonstrating that its disambiguation ability predictably scales with pretrained reconstruction performance (Fig.~\ref{fig:scaling-plots}).
While backbone features already have some ability to filter distractor images~\cite{han2025emergent}, we show that harder cases are better solved by explicitly training for this task (Table~\ref{tab:robust_feedforward_reconstruction}).
We demonstrate that \methodname's same-scene post-training generalizes well to out-of-distribution scenes --- even improving upon existing pairwise visual disambiguation methods.
Accordingly, one can leverage \methodname's post-training and insights on future frozen FFRM backbones.

Third, we introduce \textit{148 Scenes}, a visual disambiguation benchmark.
Previous datasets lack indoor scene coverage or yield image clustering scores highly sensitive to one or two image pairs.
148 Scenes is larger, more challenging, and has a more consistent definition of ``same-scene'' image groupings.

Ultimately, \methodname is a step towards an all-in-one 3D reconstruction solution (Fig.~\ref{fig:teaser}).
Within the network, the method detects outlier frames, identifies dense point correspondences, and applies guided matching to form point tracks.
The single-pass output can then be optimized directly, or potentially integrated into full reconstruction pipelines.

\section{Related Work}
\label{sec:related_work}


\begin{figure*}[t]
    \centering
    \includegraphics[width=0.95\textwidth]{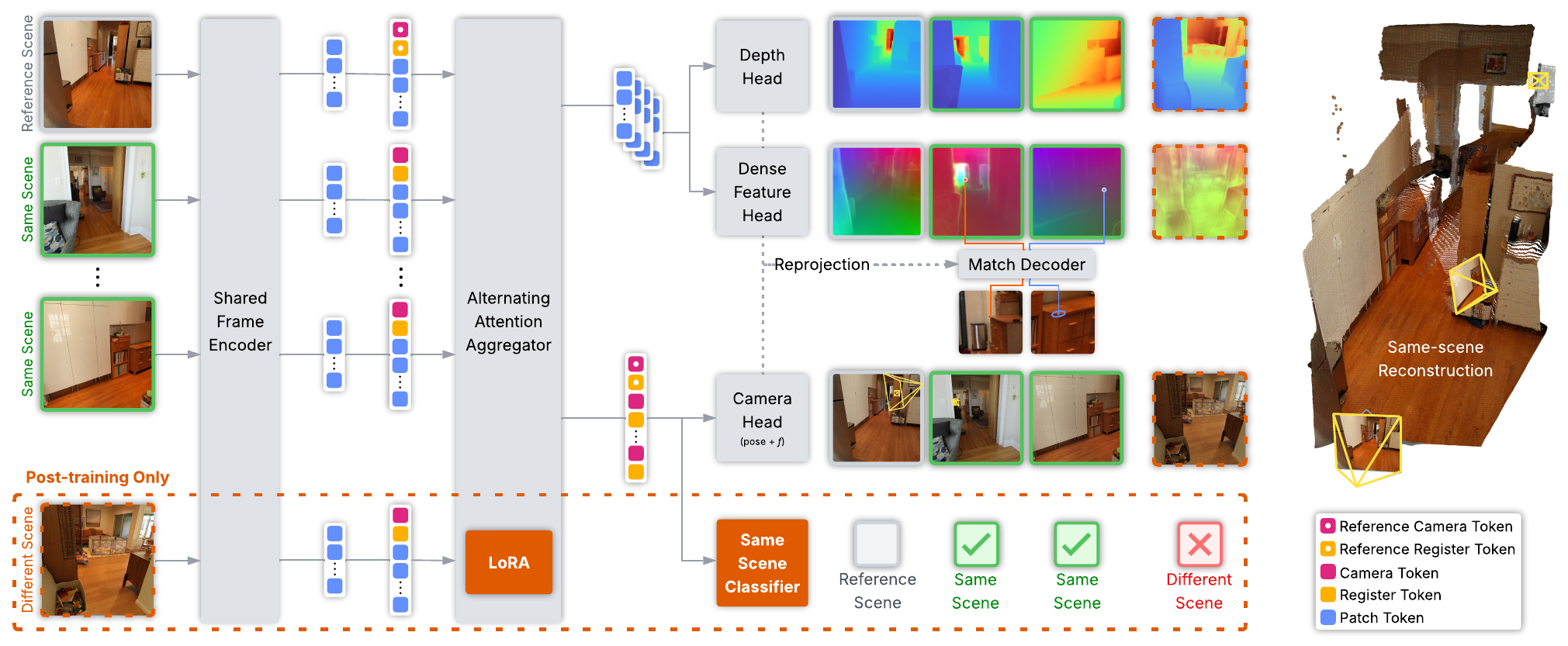}
    \caption{\textbf{Architecture diagram.}
    \methodname is a two-stage training flow.
    During pretraining, the model learns reconstruction from unordered imagery.
    During post-training, we leverage the frozen geometric priors learned in stage 1 to disambiguate images from different scenes.
    }
    \label{fig:architecture}
\end{figure*}

Visual place recognition (VPR) looks at the problem of whether an image belongs to a known scene.
Classical solutions use feature descriptors in a bag-of-words approach~\cite{6202705, 4270197}.
Among global image descriptors~\cite{Oliva2001ModelingTS}, the field has continuously improved on expressiveness and invariance \cite{arandjelovic2016netvladcnnarchitectureweakly, RTC18a,Berton_CVPR_2022_CosPlace,Berton_2023_EigenPlaces,ali2023mixvpr, Izquierdo_CVPR_2024_SALAD,keetha2023anyloc, izquierdo2024closethereboostinggeographic} with the state of the art being MegaLoc~\cite{berton2025megalocretrievalplace}. 
A corollary line of work is multi-reference VPR, which attempts to use multiple views of one place~\cite{9310189,li2026hops,rajani2026displacediscriminativeplaceprojections}.
However, VPR methods focus on fast retrieval and rely on cosine similarity, limiting their cross-view reasoning.
\methodname goes beyond cosine similarity and directly models multi-view 3D relations.
This is inspired by classical reconstruction pipelines that use geometric verification for robustness against visual ambiguity. 

Classical matching algorithms find image keypoint correspondences with handcrafted verification (\eg, a ratio test~\cite{Lowe:2004} on descriptor matches followed by RANSAC~\cite{FISCHLER1987726}).
Learned pairwise matchers~\cite{sarlin20superglue,lindenberger2023lightglue,sun2021loftr,wang2024efficient,jiang2024Omniglue,edstedt2024roma, edstedt2026romav2harderbetter} improve correspondence search using geometric consistency.
MV-RoMa~\cite{lee2026mvromapairwisematchingmultiview} uses pairwise tracks; contemporaneous MVLoMa~\cite{lu2026mvlomamultiviewlocalfeature} uses geometry-aware descriptors. \methodname seeds guided matches from multi-view geometry.

Given pairwise image correspondences, SfM methods~\cite{schoenberger2016sfm, schoenberger2016mvs, pan2024glomap} build out multi-view point tracks and then rely on the consistency of correspondences to decide when to split a reconstruction.
Heinly \etal~\cite{10.1007/978-3-319-10593-2_51} proposed a post-processing method that detects duplicates based on missing correspondences.
Other works act as a pre-filter step in SfM ~\cite{5995549, Zach2010DisambiguatingVR, zach2008}.
More recently, GLUEMAP~\cite{pan2026globalstructurefrommotionmeetsfeedforward} and HiSfM~\cite{zhao2026hisfmdisambiguatingstructurefrommotionscaffoldanchored} use learned pairwise disambiguators as pre-filters for SfM.
These multi-stage approaches add multi-view and 3D information to the disambiguation task \textit{after} SfM.
\methodname, on the other hand, tackles the disambiguation and multi-view reconstruction jointly. 

Other recent works train binary classifiers for pairwise visual disambiguation, specifically geared towards SfM.
Doppelgangers~\cite{cai2023doppelgangers} trains a convolutional network, and
Doppelgangers++ (DG++)~\cite{xiangli2025doppelgangers} improves on this by using frozen Mast3r \cite{leroy2024groundingimagematching3d} features.
XDG \cite{chen2026xdgacceleratedvisualdisambiguation} shows that the camera tokens produced by DA3~\cite{depthanything3} contain information for 3x faster visual disambiguation.
Contemporaneous to our work, FlexGlue~\cite{lindenberger2026flexglue} jointly trains a pairwise dense matcher and visual disambiguator.
DG++, XDG, and FlexGlue only look at pairwise relations and are used as pre-processing steps for SfM.
In contrast, \methodname uses an FFRM at its core to provide multi-view visual disambiguation while also producing poses, depth, and correspondences. 

Unlike classical SfM, FFRMs~\cite{wang2025vggtvisualgeometrygrounded, wang2026vggtomega, depthanything3, wang2025pi} directly regress depth, camera poses, and point maps without explicitly looking at pairwise matching. However, they still need a way of detecting outliers.
RobustVGGT~\cite{han2025emergent} shows that final-layer features of VGGT are discriminative and can be used in a zero-shot fashion to identify distractors in an image set. Co-VGGT~\cite{ziliotto2026vggtknowsoverlapprobing} trains a lightweight head to predict co-visibility within a single scene on top of VGGT, but it does not explore its visual disambiguation abilities.
We argue that pairwise co-visibility is sub-optimal for establishing same-scene status when multi-view context is given --- it is better to jointly consider all images.
\methodname trains for this, allowing for built-in outlier rejection and producing more accurate reconstructions with multi-view track generation.

\section{Method}
\label{sec:method}

\subsection{Model Architecture}
Our architecture, as shown in Fig.~\ref{fig:architecture}, uses a modified VGGT-$\Omega$~\cite{wang2026vggtomega} backbone with two additional heads: Same Scene (Sec.~\ref{subsubsec:same_scene}) and Dense Matching (Sec.~\ref{subsubsec:dense_match}). 

\paragraph{Frame Encoder.}
\label{subsubsec:frame_encoder}
We use a DINOv3~\cite{simeoni2025dinov3} encoder and its initial weights. Additionally, we add a small CNN branch for use by our dense matcher head (Sec.~\ref{subsubsec:dense_match}).

\paragraph{Depth Head.}
We inherit the dense prediction transformer (DPT) from VGGT-$\Omega$~\cite{wang2026vggtomega}, except we activate depth with softplus and predict log variance for depth confidence.

\paragraph{Camera Head.}
Our camera head follows the VGGT-$\Omega$~\cite{wang2026vggtomega} architecture using both register and camera tokens but restores the 4-stage iterative decoder described in VGGT~\cite{wang2025vggtvisualgeometrygrounded} for final pose and focal length predictions.

\subsubsection{Same-Scene Classifier}
\label{subsubsec:same_scene}
We introduce a same-scene classifier to detect whether frame $i$ belongs to the same scene as frame 0.
A frame is defined as being in the same scene as frame 0 if it can be connected via a chain of overlapping imagery (more details in Sec.~\ref{subsubsec:frame_sampling}).
Our same-scene classifier reads register and camera tokens from the final frame and global attention blocks of our backbone. The frame and global tokens are concatenated along their embedding dimension. The concatenated camera and register tokens from all frames are passed through 4 self-attention blocks, after which a small MLP is applied per frame to produce a final same-scene logit.
Similar to XDG~\cite{chen2026xdgacceleratedvisualdisambiguation}, we find that using LoRA on just the alternating attention aggregator improves the classifier's performance.
We leave the frame encoder fully frozen.

\subsubsection{Dense Matching Head}
\label{subsubsec:dense_match}
VGGT-$\Omega$~\cite{wang2026vggtomega} introduced a 2D matching loss on the final patch tokens which was shown to improve reconstruction quality. We take this further by including a dense matcher at pixel resolution. Our dense matcher takes inspiration from RoMa-V2~\cite{edstedt2026romav2harderbetter} and MV-RoMa~\cite{lee2026mvromapairwisematchingmultiview}. MV-RoMa seeds multi-view matching with pairwise tracks; we instead seed guided matching with jointly predicted multi-view camera and depth.

\paragraph{Per-pixel Features.}
Our dense matching head is based on the same DPT architecture as our depth head. 
Unlike the depth head, it adds no position embedding and predicts 128-dimensional features per pixel.

\paragraph{Per-pair Scoring.}
Per-pixel matches for each ``anchor'' frame can be computed against every other ``query'' frame.
An initial match is found by lifting anchor pixel $a$'s depth into 3D and reprojecting into query pixel $q$.
The per-pixel features and frame encoder features for $a$ and $q$ are all concatenated and then fed to a small MLP with outputs $o = [o_1, \dots, o_6] \in \mathbb{R}^6$.
There are then 3 total outputs per pixel:
(1) Match logit $z = o_1$ indicates if $q$ is within the trained radius of the true match.
(2) $\boldsymbol{\delta} = (\Delta x, \Delta y) = [o_2, o_3]^T$ is the pixel offset from $q$ to the predicted match.
(3) Covariance $\Sigma = LL^T$ models a Gaussian centered at the offset, with
\begin{equation}
L = \begin{bmatrix}
  e^{\ell_4} & 0 \\ o_6 & e^{\ell_5}
\end{bmatrix},
\ell_i = \mathrm{clip}\left(o_i, \ln\sigma_{\min}, 3\right),
\end{equation}
where $\sigma_{\min} = 0.25$ px.

\subsection{Pretraining}
During pretraining, our goal is to learn 3D geometric priors and robust wide-baseline matching through a 3D reconstruction objective.

\subsubsection{Pretraining Data}
We assembled many public and internally collected data sources for pretraining.
In total, the pretraining dataset consists of approximately 1.7 million scenes containing between 10 and 25,000 frames. The data mixture was tuned to prioritize viewpoint and scene diversity.
A categorical breakdown of the data mixture can be found in Appendix~\ref{sec:supp_pretraining_implementation_details}.

\paragraph{Public Data Sources.}
Our public pretraining mixture comprises the following: 
ParallelDomain-4D~\cite{vanhoorick2023tcow},
OmniWorld~\cite{zhou2025omniworld},
Mid-Air~\cite{Fonder2019MidAir},
MegaSynth~\cite{jiang2024megasynth},
Map-free~\cite{arnold2022mapfree},
SynDrone~\cite{rizzoli2023syndrone},
Metropolis~\cite{mapillary2021metropolis},
InteriorNet~\cite{InteriorNet18},
StaticThings3D~\cite{MIFDB16,schroeppel2022robust},
EDEN~\cite{le21wacv},
Waymo~\cite{sun2020scalabilityperceptionautonomousdriving},
Hypersim~\cite{roberts:2021},
Taskonomy~\cite{zamir2018taskonomy},
Virtual KITTI~\cite{cabon2020vkitti2,gaidon2016virtual},
SmartPortraits~\cite{kornilova2022smartportraitsdepthpoweredhandheld},
Kubric~\cite{greff2021kubric},
ScanNet~\cite{dai2017scannet},
CO3D~\cite{reizenstein21co3d},
UnrealStereo4K~\cite{Tosi2021CVPR},
uCO3D~\cite{liu24uco3d},
TartanAir~\cite{wang2020tartanairdatasetpushlimits},
Spring~\cite{mehl2023spring,oei2026robustspring},
ScanNet++~\cite{yeshwanthliu2023scannetpp},
Mapillary Planet-Scale Depth~\cite{LpezAntequera2020MapillaryPD},
DynamicStereo~\cite{karaev2023dynamicstereo},
DL3DV-10K~\cite{ling2024dl3dv},
BlendedMVS~\cite{yao2020blendedmvs},
BEDLAM~\cite{Black_CVPR_2023},
Aria Synthetic Environments (ASE)~\cite{avetisyan2024scenescript},
and MegaScenes~\cite{tung2024megascenes}.

\paragraph{Internal Data Sources.}

In addition to publicly available data, we collected a large set of internal data consisting of real egocentric captures, short video sequences, synthetic object renderings, and synthetic scene renderings.

\subsubsection{Frame Sampling}
\label{subsubsec:frame_sampling}
During training, we sample scenes to produce a random covisible set with an emphasis on viewpoint diversity.

\paragraph{Covisibility.} 
For every frame pair $(i, j)$ in a scene, we compute a covisibility score $s_{ij}$. A surface point in frame $i$ is considered seen by frame $j$ if its projection falls in front of the camera with matching depth and compatible normals:
\begin{equation}
\label{eq:covis}
 |z' - z_j| \le 0.03\, z_j, \qquad \mathbf{n}_i^{\top}\mathbf{n}_j \ge 0. 
\end{equation}
Then, $s_{ij} = (C_{ij} + C_{ji}) / (V_i + V_j) \in [0, 1]$, where $C_{ij}$ is the number of $i$'s points seen by $j$, and $V_i$ counts $i$'s valid points. 
This measures shared surfaces.

\paragraph{Sampling.}
Starting from a random seed frame, each step transitions from the current frame $f$ to an unvisited frame $j$ satisfying $s_{fj} > \tau$ (where $\tau$ is a threshold tuned per dataset). We select $j$ with probability $P(j) \propto w(s_{fj})\, b_j$:
\begin{equation}
b_j = 1 + 2\min\!\left(\frac{\theta_j}{30^\circ}, 1\right) + 2\left(1 - \left|\hat{\mathbf{t}}_j \cdot \mathbf{z}_0\right|\right). 
\end{equation}
Here, $w(s)$ favors wide baselines by assigning weights of $3$ for $s \le 0.1$, $2$ for $s \le 0.3$, and $1$ otherwise. The boost factor $b_j \in [1, 5]$ prioritizes frames with large rotation $\theta_j$ or sideways displacement $\hat{\mathbf{t}}_j$ relative to the seed's viewing direction $\mathbf{z}_0$.

\subsubsection{Losses}
\paragraph{Scale Normalization.}
Unless noted, we normalize ground truth (GT) by frame 0's median point distance.

\paragraph{Camera Loss.} Following the published implementation of VGGT~\cite{wang2025vggtvisualgeometrygrounded}, we use $K=4$ iterative decoding steps:
\begin{equation}
    \mathcal{L}_{\text{camera}} = \frac{1}{K}\sum_{k=1}^{K} \gamma^{K-k} \Big[ \lambda_t \mathcal{L}_t^{(k)} + \lambda_q \mathcal{L}_q^{(k)} + \lambda_f \mathcal{L}_f^{(k)} \Big]
\end{equation}
where $\lambda_t=1$, $\lambda_q=1$, $\lambda_f=0.5$, and $\gamma=0.6$. 
Each loss $\mathcal{L}_m$ ($m \in \{t,q,f\}$) is the mean L1 error over the $N$ frames:
\begin{equation}
\begin{aligned}
    \mathcal{L}_m^{(k)} &= \frac{1}{d_m N}\sum_{i=1}^{N} \big\| \hat{\mathbf{m}}_i^{(k)} - \mathbf{m}_i \big\|_1
\end{aligned},
\end{equation}
where $d_m$ is the dimension of $m$.
All GT transforms are computed w.r.t. frame 0.
To prevent extreme gradients, each L1 error in $\mathcal{L}_t$ is clamped to 100.

\paragraph{Depth Loss.}
Our depth loss is a Gaussian CRPS~\cite{Gneiting2007StrictlyPS} weighted by predicted point depth.
\begin{equation}
\begin{aligned}
    \mathcal{L}_{\text{depth}} = \frac{1}{|\Omega|}\sum_{p \in \Omega} (1 + \frac{1}{d_p}) \, \mathrm{CRPS}\!\left(\hat{d}_p - d_p;\ \sigma_p\right)
\end{aligned}
\end{equation}
where $\hat{d}_p$ and $\sigma_p$ are the predicted depth and standard deviation at pixel $p$, and $d_p$ is the GT depth normalized by the scene scale. The set $\Omega$ contains valid GT pixels. We found that a Gaussian CRPS produced more stable gradients.

\paragraph{Point Loss.}
Our point loss unprojects predicted and GT depth through the camera parameters into frame 0 and compares the resulting points using a Tukey ~\cite{Beaton01051974} loss:
\begin{equation}
\begin{aligned}
    \mathcal{L}_{\text{recon}} = \frac{1}{|\Omega|}\sum_{p \in \Omega} \rho_c\!\left(\big\|\hat{\mathbf{x}}_p - \mathbf{x}_p\big\|_2\right)
\end{aligned}
\end{equation}
where $\hat{\mathbf{x}}_p$ is the predicted 3D point, $\mathbf{x}_p$ is the GT point normalized by the scene scale, and $\rho_c$ is the Tukey loss with $c = 1$. We found that using a Tukey loss was important to prevent unstable gradients during training.

\paragraph{Dense Match Loss.}
We sample 4096 GT correspondences as described in \ref{eq:covis}. For each correspondence $(\mathbf{p}_a, \mathbf{p}_b)$, the pair MLP scores the anchor $\mathbf{p}_a$ against queries in frame $b$: one positive $\mathbf{q}^{+}$ within $2$ px of $\mathbf{p}_b$; one far negative at least $3$ px away, placed on $\mathbf{p}_a$'s epipolar line half the time and anywhere in the frame otherwise; and four near negatives in the $3$--$16$ px ring around $\mathbf{p}_b$, to ensure that correspondences have strong local maxima. Each pair yields a match logit $z$, an offset $\boldsymbol{\delta}$ and a $2 \times 2$ offset covariance $\Sigma$. With the positive residual $\mathbf{r} = \mathbf{p}_b - (\mathbf{q}^{+} + \boldsymbol{\delta})$,
\begin{equation}
    \mathcal{L}_{\text{match}} = \mathcal{L}_{\text{BCE}}(z) \;+\; \rho_{\text{Charb}}(\mathbf{r}) \;+\; 10^{-3}\, \mathcal{L}_{\text{NLL}}\!\left(\operatorname{sg}(\mathbf{r});\ \Sigma\right)
\end{equation}
where $\mathcal{L}_{\text{BCE}}$ is binary cross-entropy with positives and negatives evenly weighted, $\rho_{\text{Charb}}$ is a generalized Charbonnier loss ($\alpha = 0.5$, $c = 0.32$ px), and $\mathcal{L}_{\text{NLL}}$ is the Gaussian negative log-likelihood of the stop-gradient residual $\operatorname{sg}(\mathbf{r})$, applied only when $\|\mathbf{r}\| < 8$ px. Following RoMa v2~\cite{edstedt2026romav2harderbetter}, the offset and its uncertainty are trained by separate losses, so a large predicted $\Sigma$ cannot excuse an offset error.

\paragraph{Total Pretraining Loss.}
The overall objective during the pretraining phase is as follows: $\mathcal{L}_{\text{pretrain}} = 5.0 \, \mathcal{L}_{\text{camera}} + 1.0 \, \mathcal{L}_{\text{depth}} + 0.5 \, \mathcal{L}_{\text{recon}} + 0.1 \, \mathcal{L}_{\text{match}}$.

\paragraph{Augmentation.}
We apply the same augmentation strategy as VGGT-$\Omega$~\cite{wang2026vggtomega}. 
Each batch uses one random aspect ratio between $0.33$ and $1.33$ at a fixed area of approximately $512^2$ pixels.
Each sequence is cropped by up to half size in 25$\%$ of samples.
Photometric augmentations are color jitter (brightness, contrast and saturation $0.5$, hue $0.1$, $p = 0.9$), Gaussian blur ($p = 0.05$), grayscale ($p = 0.05$), and Gaussian noise ($\sigma = 0.02$, $p = 0.5$).
They are applied identically across a sample's frames $70\%$ of the time and independently per frame otherwise.
During pretraining, each frame also has one random rectangle of $32$--$128$ px per side masked out with probability $0.05$.

\subsection{Post-training}
\label{subsec:post-training}

\paragraph{Post-training Data.}
To post-train our same-scene classifier, we use Structured3D~\cite{Structured3D}. This dataset consists of 3,500 realistic synthetic indoor home scenes captured from many viewpoints. We chose this dataset for post-training to test how well our method will generalize.

\paragraph{Mixed Scene Sampling.}
 To supervise same-scene classification, half of the sequences mix frames from two scenes. For a sequence of $S$ frames, we draw a number of negatives $k \in \{1, \dots, \max(1, S-2)\}$ uniformly among the splits the source can fill. The seed (frame 0) and $S-1-k$ positives come from a covisibility walk in the anchor scene as described in Sec.~\ref{subsubsec:frame_sampling}, and the $k$ negatives from a second walk in a negative scene. All frames after the seed are then shuffled, so a negative's position reveals nothing, and each frame is labeled same-scene if it comes from the seed's scene.
Negative scenes are chosen from a set that is guaranteed to have no overlap with the positive scene.
In our experiments, we simply select these negative scenes randomly, but we have seen that better performance can be achieved through hard negative mining with MegaLoc~\cite{berton2025megalocretrievalplace}. 

\subsubsection{Losses}
\paragraph{Same-Scene Loss.} 
The same-scene head predicts a logit $z_i$ for every frame $i \ge 1$, indicating whether frame $i$ shows the same scene as frame 0. We train it with a sigmoid focal loss~\cite{lin2018focallossdenseobject} ($\alpha =0.5$ and $\gamma=1$) against the label $y_i \in \{0, 1\}$:
\begin{equation}
    \mathcal{L}_{\text{same}} = \frac{1}{S-1}\sum_{i=1}^{S-1} \mathrm{FL}\!\left(\sigma(z_i),\, y_i\right).
\end{equation}
It is important to exclude frame 0 from the loss. Otherwise, the model dedicates too much capacity to making sure frame 0's logits are high to the detriment of other frames.

\section{Experiments}
\label{sec:experiments}

\begin{table*}[t!]
\centering
\caption{\textbf{Visual disambiguation.} \methodname achieves the highest AP on \textit{148 Scenes}, and its multi-view clustering achieves the highest AMI on \textit{148 Scenes}.
\besttext{Best}, \secondtext{second~best}, and \thirdtext{third~best} results are highlighted.
}
\small
\setlength{\tabcolsep}{8pt}
\renewcommand{\arraystretch}{0.923}
\begin{tabular}{ll cccc ccc}
\toprule
\multirow{3}{*}{\textbf{Method}} & \multirow{3}{*}{\textbf{Training Data}}
  & \multicolumn{4}{c}{\textbf{Pairwise Visual Disambiguation}}
  & \multicolumn{3}{c}{\textbf{Clustering}} \\
\cmidrule(lr){3-6} \cmidrule(lr){7-9}
  & & \multicolumn{2}{c}{\textbf{148 Scenes}}
  & \multicolumn{2}{c}{\textbf{Visym}}
  & \textbf{IMC 2025}
  & \multicolumn{2}{c}{\textbf{148 Scenes}} \\
\cmidrule(lr){3-4} \cmidrule(lr){5-6} \cmidrule(lr){7-7} \cmidrule(lr){8-9}
  & & AP & ROC AUC
  & AP & ROC AUC
  & AMI & AMI & Runtime \\
\midrule
MegaLoc & 5 Sources~\cite{berton2025megalocretrievalplace} & 0.823 & 0.877 & 0.920 & 0.902  & 0.748 & 0.767 & 0.4 s \\
\midrule
DG++ & DG                        & 0.836 & 0.764 & 0.962 & 0.925 & 0.688 & 0.717 & 51 s \\
DG++ & DG + Visym          & 0.848 & 0.790 & \second{0.992} & 0.986 & 0.690 & 0.697 & 51 s \\
XDG             & DG + Visym          & 0.890 & 0.856 & \best{0.994} & \best{0.992} & 0.664 & 0.717 & 15 s \\
FlexGlue & 8 Sources + DG~\cite{lindenberger2026flexglue} & \second{0.917} & 0.876 & \third{0.987} & 0.977 & \best{0.861} & 0.778 & 18 s \\
\midrule
DG++ (retrained) & Pairwise S3D      & \third{0.916} & \third{0.900} & 0.985 & 0.977 & 0.706 & 0.827 & 51 s \\
XDG (retrained)             & Pairwise S3D      & 0.906 & 0.888 & 0.983 & 0.979 & 0.749 & 0.825 & 15 s \\
\midrule
\methodname (ours)               & Pairwise S3D      & 0.913 & \second{0.915} & \second{0.992} & \third{0.988} & \third{0.782} & \third{0.840} & 85 s \\
\methodname (ours)               & Multi-view S3D &\best{0.944} & \best{0.941} & \best{0.994} & \second{0.991} & 0.778 & \second{0.849} & 85 s \\
\quad - multi-view               &    & - & - & - & - & \second{0.804} & \best{0.921} & 74 s \\
\bottomrule
\end{tabular}
\label{tab:disambiguation}
\end{table*}

\subsection{Evaluation Tasks and Metrics}

For fairness, all test images follow the same preprocessing (Appendix~\ref{sec:supp_evaluation_implementation_details}), so every method sees identical pixels.

\paragraph{148 Scenes.}
To increase benchmark coverage, we introduce a series of benchmarks drawn from ETH3D~\cite{schoeps2017cvpr}, LaMAR~\cite{sarlin2022lamarbenchmarkinglocalizationmapping}, LaMAria~\cite{Krishnan_2025_ICCV}, CroCoDL~\cite{crocodl}, VBR~\cite{brizi2024vbrvisionbenchmarkrome}, EuRoC~\cite{euroc}, SMERF~\cite{duckworth2024smerf}, Tanks \& Temples~\cite{Knapitsch2017TanksandTemples}, NRGBD~\cite{Azinovic_2022_CVPR}, and Seven Scenes~\cite{seven_scenes}.
It consists of a pairwise and 10-view variant. The pairwise variant (Fig.~\ref{fig:pairwise_visual_disambiguation}) contains $1{,}500$ positives, $600$ hard intra-scene negatives (different parts of the same site), and $900$ cross-scene negatives between visually similar places. Pairs were mined with MegaLoc~\cite{berton2025megalocretrievalplace}. The 10-view variant (Fig.~\ref{fig:148_scenes_reconstruction_sample})   has 131 samples with 4 sets of 10 covisible frames, 3 of which come from hard-mined negative scenes. Details on how this dataset was built can be found in Appendix~\ref{sec:supp_148_scenes_creation_details}.
We ensure no overlap with pretraining or post-training data.
\paragraph{Pairwise Visual Disambiguation.}
Given an image pair, a method scores whether both views show the same scene. We report average precision (AP) and ROC AUC on two test sets: 148 Scenes and VisymScenes, $2{,}719$ sanitized test pairs released with DG++~\cite{xiangli2025doppelgangers}.
We found that Visym test pairs contain some incorrect labels and removed them. More details can be found in Appendix~\ref{sec:supp_visym_sanitization}.

\paragraph{Scene Clustering.}
Given a set of images, clustering determines which images belong to the same scene.
In our evaluation, every image pair is scored in both orders, the two scores are averaged, and the affinity is thresholded and clustered by connected components; a single false edge therefore merges two scenes.
We sweep a global threshold and select the one that maximizes the average Adjusted Mutual Information (AMI)~\cite{ami}.
We evaluate on the $12$ training datasets of IMC 2025~\cite{image-matching-challenge-2025}, excluding haiper due to labeling errors. We also cluster the 4 scenes of each 10-view sample of 148 Scenes. IMC 2025 provides very challenging scenarios, but due to its limited test cases its AMI can be highly noisy. \Eg, FlexGlue's sparse affinities separate stairs but split amy\_gardens, leading to large swings in AMI (Appendix~\ref{sec:supp_affinity_matrices}).

\paragraph{Outlier Frame Rejection.}
Finally, we evaluate on the same task defined in RobustVGGT~\cite{han2025emergent}. Here the goal is to identify which frames belong to the scene defined by a reference frame. We use the 148 Scenes 10-view for this.

\subsection{Post-training Setup}
\label{subsec:post_training_setup}
To account for differences in the post-training data used by DG++~\cite{xiangli2025doppelgangers} and XDG~\cite{chen2026xdgacceleratedvisualdisambiguation}, we additionally post-train these models on Structured3D (S3D) with the same preprocessing, augmentation, and training hyperparameters as described in their work. We further train these models with our setup and select the best-performing variant.
All methods are trained for 5000 iterations with a 5\% warmup and a cosine learning-rate schedule ending at $10^{-6}$. Each iteration processes approximately 192 images, and all methods are evaluated at their final checkpoint.
The DG++ and XDG architectures support only pairwise supervision, so for both we train on image pairs with a 50\% positive/negative split.

We train our method under two sampling approaches:
\begin{itemize}
    \item \textbf{Pairwise Sampling}: Two-frame sequences split evenly between mixed-scene and same-scene sampling.
        \item \textbf{Multi-view Sampling}: sequences of $S \in \{2, \dots, 24\}$ frames, split evenly between same-scene and mixed-scene sampling,
        with relative length weights $w(2{:}24) = (6, 1, 1, \dots, 1)$. We choose sequence counts to fit our image budget.

\end{itemize}

\subsection{Multi-view Visual Disambiguation}
\label{subsec:multiview-disamb}

A unique characteristic of \methodname's architecture is its ability to combine the context from multiple input images to solve the task of visual disambiguation.
We show in Table~\ref{tab:disambiguation} that multi-view training can improve pairwise visual disambiguation performance.
Even on Visym, R2R is competitive with DG++ and XDG despite only being trained on S3D.
Furthermore, full multi-view clustering (\ie, feeding all inliers and outliers w.r.t. the reference frame) produces the best clustering results.
In Table~\ref{tab:robust_feedforward_reconstruction}, we demonstrate that this multi-view visual disambiguation can enable superior outlier rejection in a single forward pass while being 7x faster than XDG clustering.
Visualizations of multi-view affinity matrices are in Appendix~\ref{sec:supp_affinity_matrices}.

\subsection{Robust Feed-forward Reconstruction}
\begin{table*}[hbtp]
\centering
\captionsetup{position=bottom}
\newsavebox{\denseMatchingTableBox}
\newsavebox{\denseMatchingFigureBox}
\newlength{\denseMatchingFigureWidth}
\newlength{\denseMatchingPanelHeight}
\newcommand{\denseMatchingTableBody}{%
\begin{tabular}{lccccc}
\toprule
 & Matching & \multicolumn{2}{c}{Two-view pose} & \multicolumn{2}{c}{10-view recon.} \\
\cmidrule(lr){2-2} \cmidrule(lr){3-4} \cmidrule(lr){5-6}
Method & \makecell{EPE@25 $\downarrow$\\mean/median} & \makecell{AUC\\@3/30 $\uparrow$} & Reg. $\uparrow$ & \makecell{AUC\\@3/30 $\uparrow$} & Reg. $\uparrow$ \\
\midrule
MV-RoMa + COLMAP & 14.14/2.09 & 8.4/32.0 & 48 & 29.7/42.4 & 67 \\
RoMa v2 + COLMAP & \textbf{3.52}/\textbf{1.27} & 13.3/57.7 & 91 & 35.7/53.3 & 95 \\
FlexGlue + COLMAP & 3.92/1.44 & 16.8/60.4 & 91 & 39.5/55.5 & 96 \\
\midrule
\methodname + COLMAP & 3.53/1.36 & 16.4/61.1 & 91 & 42.3/60.9 & 82 \\
\methodname + BA & 3.53/1.36 & \textbf{53.8}/\textbf{89.0} & \textbf{100} & \textbf{58.7}/\textbf{82.4} & \textbf{100} \\
\bottomrule
\end{tabular}%
}

\newcommand{\denseMatchingTableCaption}{%
\captionof{table}{\textbf{Dense guided matching on 148 Scenes.} Pairwise EPE uses the 25$\%$ most confident matches. COLMAP runs share settings and estimated intrinsics; \methodname + BA uses feed-forward initialization and regularization.}
\label{tab:dense_matching}
}

\newcommand{\pairwiseVisualDisambiguationBody}{%
\includegraphics[
    width=\linewidth,
    keepaspectratio
]{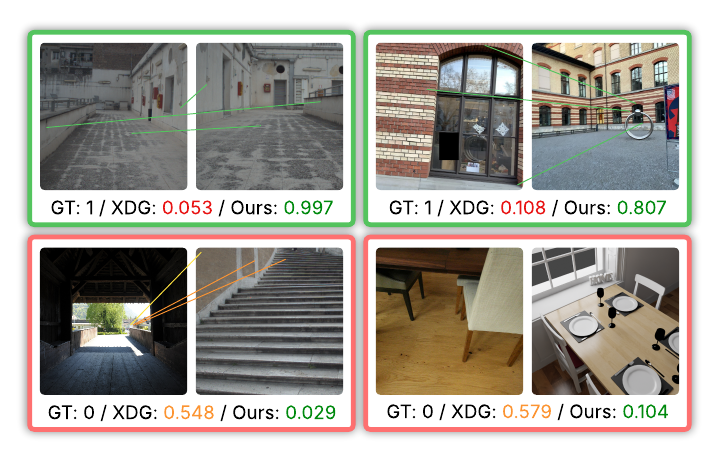}%
}

\newcommand{\pairwiseVisualDisambiguationCaption}{%
\captionof{figure}{\textbf{Pairwise Visual Disambiguation on 148 Scenes.}
    Top 3 guided matches if they exist on positive and negative pairs. We compare \methodname to XDG.}
\label{fig:pairwise_visual_disambiguation}
}

\sbox{\denseMatchingTableBox}{%
    \small
    \renewcommand{\arraystretch}{0.92}%
    \setlength{\aboverulesep}{0.3ex}%
    \setlength{\belowrulesep}{0.5ex}%
    \setlength{\tabcolsep}{4pt}%
    \denseMatchingTableBody
}
\setlength{\denseMatchingFigureWidth}{%
    \dimexpr0.98\textwidth-\wd\denseMatchingTableBox\relax
}
\sbox{\denseMatchingFigureBox}{%
    \setlength{\linewidth}{0.90\denseMatchingFigureWidth}%
    \pairwiseVisualDisambiguationBody
}

\setlength{\denseMatchingPanelHeight}{%
    \dimexpr\ht\denseMatchingFigureBox+\dp\denseMatchingFigureBox\relax
}
\ifdim\dimexpr\ht\denseMatchingTableBox+\dp\denseMatchingTableBox\relax>\denseMatchingPanelHeight
    \setlength{\denseMatchingPanelHeight}{%
        \dimexpr\ht\denseMatchingTableBox+\dp\denseMatchingTableBox\relax
    }
\fi

\noindent
\begin{minipage}[t]{\denseMatchingFigureWidth}
    \vspace{0pt}
    \centering
    \parbox[c][\denseMatchingPanelHeight][c]{\linewidth}{%
        \centering\usebox{\denseMatchingFigureBox}%
    }\par
    \pairwiseVisualDisambiguationCaption
\end{minipage}%
\hspace{0.02\textwidth}%
\begin{minipage}[t]{\wd\denseMatchingTableBox}
    \vspace{0pt}
    \centering
    \parbox[c][\denseMatchingPanelHeight][c]{\linewidth}{%
        \centering\usebox{\denseMatchingTableBox}%
    }\par
    \denseMatchingTableCaption
\end{minipage}
\end{table*}

\begin{table*}[htbp]
\centering
\newsavebox{\robustReconstructionTableBox}
\newlength{\robustReconstructionTableHeight}
\newcommand{\robustReconstructionTableBody}{%
\setlength{\tabcolsep}{7pt}
\begin{tabular}{l c cccc}
\toprule
\multirow{2}{*}{\textbf{Method}}
  & \textbf{0\% Outliers}
  & \multicolumn{4}{c}{\textbf{75\% Outliers}} \\
\cmidrule(lr){2-2} \cmidrule(lr){3-6}
  & \textbf{AUC @ 3 / 30}
  & \textbf{AUC @ 3 / 30} & \textbf{Prec.} & \textbf{AP} & \textbf{Time (s)} \\
\midrule
VGGT                   & 36.2 / 71.4 & 24.4 / 66.0 & 0.231 & -     & 1.6 \\
\quad + RobustVGGT     & - / -       & 24.4 / 66.2 & 0.235 & 0.967 & 3.2 \\
\midrule
VGGT-$\Omega$          & 51.2 / 81.4 & 25.6 / 70.9 & 0.231 & -     & 1.7 \\
\quad + RobustVGGT     & - / -       & 26.1 / 71.9 & 0.238 & 0.785 & 3.3 \\
\quad + MegaLoc clustering     & - / -       & 25.6 / 70.9 & 0.231 & 0.873 & 2.1 \\
\quad + XDG clustering & - / -       & 35.0 / 73.9 & 0.308 & 0.963 & 16.8 \\
\midrule
GLUEMAP + XDG & 48.9 / 78.9       & 43.5 / 71.0 & 0.231 & - & 379 \\
\midrule
\methodname (ours)        & 44.8 / 80.5 & 22.6 / 69.6 & 0.231 & -     & 2.2 \\
\quad + clustering        & - / -       & 35.1 / 75.1 & 0.416 & 0.972 & 86.0 \\
\quad + same-scene filter & - / -       & 40.2 / 79.0 & \textbf{0.690} & \textbf{0.976} & 2.6 \\
\quad + BA                & \textbf{57.4} / \textbf{82.8} & \textbf{54.3} / \textbf{81.8} & \textbf{0.690} & \textbf{0.976} & 3.6 \\
\bottomrule
\end{tabular}%
}

\newcommand{\robustReconstructionTableCaption}{%
\captionof{table}{\textbf{Robust Feed-forward Reconstruction.} 148 Scenes 10-view reconstruction with outlier frames; pose accuracy and precision are evaluated at 100$\%$ recall.
Times are end-to-end.}
\label{tab:robust_feedforward_reconstruction}
}

\sbox{\robustReconstructionTableBox}{%
    \small
    \renewcommand{\arraystretch}{0.92}%
    \setlength{\aboverulesep}{0.3ex}%
    \setlength{\belowrulesep}{0.5ex}%
    \setlength{\tabcolsep}{4.0pt}%
    \robustReconstructionTableBody
}
\setlength{\robustReconstructionTableHeight}{%
    \dimexpr\ht\robustReconstructionTableBox+\dp\robustReconstructionTableBox\relax
}

\noindent
\begin{minipage}[t]{0.70\textwidth}
    \vspace{0pt}
    \centering
    \usebox{\robustReconstructionTableBox}
    \robustReconstructionTableCaption
\end{minipage}%
\hspace{0.02\textwidth}%
\begin{minipage}[t]{0.27\textwidth}
    \vspace{0pt}
    
\centering
\includegraphics[
    width=\linewidth,
    height=\robustReconstructionTableHeight,
    keepaspectratio
]{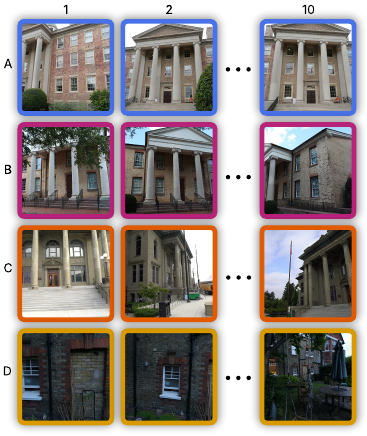}
\captionof{figure}{\textbf{148 Scenes 10-view Sample.}
Four scenes with 10 views each.
}
\label{fig:148_scenes_reconstruction_sample}

\end{minipage}
\end{table*}

The authors of ~\cite{han2025emergent} found that feed-forward reconstruction methods are particularly sensitive to outlier frames and showed a training-free technique to detect these outlier frames. In Table~\ref{tab:robust_feedforward_reconstruction}, we show our same-scene classifier outperforms existing outlier rejection methods and yields the most accurate reconstructions after bundle adjustment.

\paragraph{Dense guided matching for bundle adjustment.}

Following a forward pass on our inlier set, we extract correspondences with our
dense matching head.
Its features are decoded from the alternating-attention trunk, so every frame's descriptors, depth, and camera are predicted jointly with all other frames in context.
Each anchor pixel $p_a$ in frame $i$ with confident predicted depth is lifted to 3D with that depth and projected into every co-visible frame $j$, giving an initial estimate $\hat{p}_b$.
The head scores candidates in a small window around $\hat{p}_b$ and regresses a sub-pixel offset and a $2\times2$ covariance for the best one.
The match $(p_a, p_b, \Sigma_b)$ is kept only if it passes uniqueness, confidence, precision, and forward--backward consistency checks, so each anchor yields a track over the frames that observe it.
Robust BA refines cameras and depth from their feed-forward initialization, whitens residuals by $\Sigma_b$, and regularizes towards those predictions.

Table~\ref{tab:dense_matching} compares matches under identical COLMAP settings with estimated intrinsics. \methodname + COLMAP improves 10-view pose AUC over both RoMa v2 and FlexGlue, but registers fewer frames. Our native \methodname + BA achieves higher pose AUC and full registration. Pairwise end-point-error (EPE) is comparable to RoMa v2's; multi-view context reduces low-overlap EPE by 40$\%$ relative to pairwise inference of \methodname.
Appendix~\ref{sec:supp_guided_matching_and_ba_setup} describes the algorithm and matching results further.

\subsection{Ablation Studies and Discussion}

Unless otherwise specified, all ablations use the 1B version of \methodname and are all trained on all 1.7 million scenes with the same distribution for 240k steps with 1536 images per iteration.
All post-training follows the multi-view setup described in Sec.~\ref{subsec:post_training_setup}.

\paragraph{Scaling Pretraining Data and Model Size.}
\begin{figure}[htbp]
    \centering
    \includegraphics[width=\columnwidth]{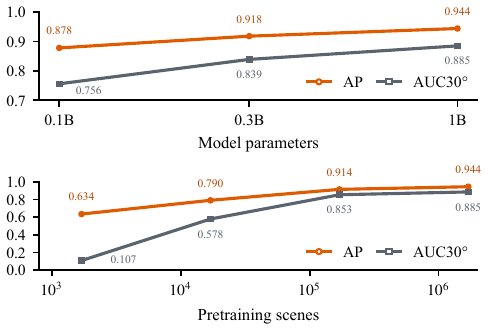}
    \caption{\textbf{Impact of Pretraining Scale on Visual Disambiguation.} We evaluate the impact of both model size and number of scenes during pretraining on 148 Scenes with pairwise visual disambiguation (AP) and feed-forward pairwise pose regression (AUC30). All models were trained on the same number of tokens.}
    \label{fig:scaling-plots}
\end{figure}

In Fig.~\ref{fig:scaling-plots}, we observe that both data and model scale improve AP and pairwise pose AUC30 on 148 Scenes.
At a fixed training-token budget, their co-improvement suggests geometric pretraining as a route to stronger visual disambiguation.
Table~\ref{tab:backbone_comparisons} shows a broadly similar association across existing VGGT-based backbones.

\paragraph{Post-training Data Efficiency.}
\begin{figure}[htbp]
    \centering
    \includegraphics[width=\columnwidth]{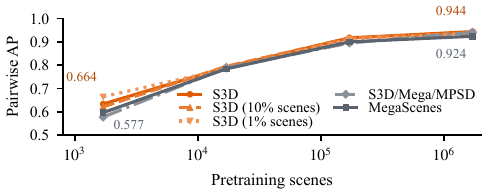}
    \caption{\textbf{Post-training Data Ablation.} We compare 5 different post-training mixes including S3D~\cite{Structured3D}, Mega Scenes~\cite{tung2024megascenes}, and MPSD~\cite{LpezAntequera2020MapillaryPD} on our pretraining ablation backbones.}
    \label{fig:post-training-data-ablation}
\end{figure}

In Fig.~\ref{fig:post-training-data-ablation}, we observe that improving post-training data diversity cannot compensate for poor reconstruction performance in our pretrained backbone. Even at 1$\%$ of our synthetic S3D~\cite{Structured3D} scenes (35 scenes and $<1$k frames), \methodname scores $93.8$ AP. This suggests that our register and camera tokens already contain the signals for visual disambiguation. This insight is particularly important for the task of visual disambiguation where it is often difficult to mine diverse negative samples due to the limited availability of GPS ground truth indoors.

\paragraph{Multi-view Pretraining.}
Pretraining with a two-view frame sampling strategy slightly increases pairwise AUC30 from $88.5$ to $89.4$, but reduces AP from $94.4$ to $92.8$. The model retains most of its pairwise visual disambiguation performance but loses the benefits of multi-view visual disambiguation described in Sec.~\ref{subsec:multiview-disamb}, dropping AMI on 148 Scenes from $0.921$ to $0.869$.

\paragraph{Dense Matching.}
Pretraining without the dense matching objective described in Sec.~\ref{subsubsec:dense_match} yields comparable results with AP slightly decreasing from $94.4$ to $94.1$ and pairwise AUC30 decreasing from $88.5$ to $88.2$.
The impact of dense matching is most apparent when used in downstream bundle adjustment where AUC3 improves by $12.6$ points (Table~\ref{tab:robust_feedforward_reconstruction}).

\paragraph{Same-scene Head.}
In Table~\ref{tab:cumulative_ablation}, we evaluate different architecture and sampling strategies for our same-scene head. We find that while our backbone already has strong zero-shot disambiguation abilities, post-training on a relatively small multi-view dataset like S3D improves both pairwise and multi-view visual disambiguation.

\begin{table}[tbp]
\centering
\small
\resizebox{\columnwidth}{!}{%
\begin{tabular}{llccc}
\toprule
 & & \multicolumn{1}{c}{\textbf{Pair.}} & \multicolumn{2}{c}{\textbf{Multi-view}} \\
\cmidrule(lr){3-3} \cmidrule(lr){4-5}
\textbf{Architecture} & \textbf{Sampling} & \textbf{AP}$\uparrow$ & \textbf{AP}$\uparrow$ & \textbf{P@100}$\uparrow$ \\
\midrule
Blk 15 dot prod & -- & 0.934 & 0.952 & 0.232 \\
Blk 15 lin probe & 2-24, pairs$6\times$ & 0.913 & 0.967 & 0.406 \\
Final lin probe & 2-24, pairs$6\times$ & 0.930 & 0.969 & 0.444 \\
Final MLP probe & 2-24, pairs$6\times$ & 0.938 & 0.968 & 0.523 \\
Final trans + MLP & 2-24, pairs$6\times$ & 0.939 & \textbf{0.978} & 0.488 \\
Final trans + MLP + LoRA & pairs only & 0.913 & 0.953 & 0.402 \\
Final trans + MLP + LoRA & 2-24, pairs$6\times$ & \textbf{0.944} & 0.976 & \textbf{0.690} \\
\bottomrule
\end{tabular}
}
\caption{\textbf{Same-scene head ablation.} From zero-shot to our final configuration, we ablate both the architecture and sampling strategy of our same-scene head.
P@100 is precision at 100\% recall.
}
\label{tab:cumulative_ablation}
\end{table}

\begin{table}[htbp]
\centering
\small
\setlength{\tabcolsep}{4pt}
\begin{tabular}{l c c cc c}
\toprule
\multirow{2}{*}{\textbf{Backbone}} 
  & \multirow{2}{*}{\textbf{\# Reg.}}
  & \textbf{Pairwise} 
  & \multicolumn{2}{c}{\textbf{AP}} 
  & \multirow{2}{*}{\textbf{AMI}} \\
\cmidrule(lr){4-5}
  & 
  & \textbf{AUC30}
  & 148 Scenes & Visym 
  & \\
\midrule
VGGT          & 4  & 79.1 & 0.884 & 0.988 & 0.673 \\
VGGT-$\Omega$ & 16 & 84.3 & 0.948 & 0.993 & 0.774 \\
\methodname      & 8  & 88.5 & 0.944 & 0.994 & 0.778 \\
\bottomrule
\end{tabular}
\caption{\textbf{Backbone alternatives.} We evaluate our method on top of existing VGGT backbones and observe a similar AUC correlation with pairwise visual disambiguation performance. }
\label{tab:backbone_comparisons}
\end{table}

\subsection{Zero-shot Visual Disambiguation}
\begin{figure}[htpb]
    \centering
    \includegraphics[width=\columnwidth]{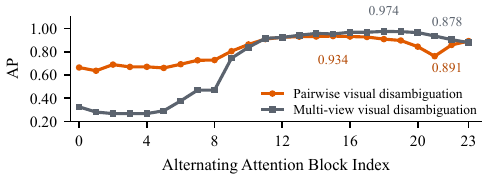}
    \caption{\textbf{Zero-shot Visual Disambiguation on 148 Scenes.} Raw camera/register-token dot-product AP across all attention blocks.}
    \label{fig:zero-shot-dot-product}
\end{figure}

Fig.~\ref{fig:post-training-data-ablation} shows that R2R has high data efficiency in post-training --- only a minimal amount of data is required.
This suggests that the pretrained backbone already encodes the necessary visual signals, and that post-training is just a calibration.
To test this, we analyze the zero-shot visual disambiguation performance of our pretrained backbone via a dot product on register and camera tokens.
Fig.~\ref{fig:zero-shot-dot-product} shows that these signals peak in the back half of our aggregator with pairwise AP at 0.934.
The trade-off for zero-shot is that precision at 100\% recall significantly decreases (Table~\ref{tab:cumulative_ablation}).

\section{Conclusion}
\label{sec:conclusion}

We presented \methodname, a data-efficient method for multi-view visual disambiguation which outperforms existing methods on visual disambiguation and outlier frame rejection.
We showed that the output quality of \methodname predictably improves with reconstruction performance in the target domain, providing a key insight for further improvements on the task.
We demonstrated how \methodname's built-in guided matching mechanism can be used to improve camera pose accuracy.
We conclude that geometric pretraining is a strong foundation for visual disambiguation and hope that the community uses these insights to produce more robust feed-forward reconstruction models moving forward.

\paragraph{Future Work.}
\methodname's results depend on the selection of frame 0, making it limited in how large and how many scenes it can reconstruct in a single pass. Our method was developed with a GLUEMAP-like approach for large-scale reconstruction in mind. However, we believe that the insights in this work can be applied in a fully relative architecture allowing for both the scene clustering and multi-scene reconstruction task to be solved in a single pass. Early explorations down this path can be found in Appendix~\ref{sec:supp_single_pass_relative_classifier}.

\clearpage
\appendix
\twocolumn[
  \centering
  \Large
  \textbf{Appendix}\\
  \vspace{1.0em}
]
\addtocontents{toc}{\protect\setcounter{tocdepth}{1}}

This appendix provides additional implementation details, experiments, and alternative approaches for Reconstruct to Recognize (\methodname).

\tableofcontents

\section{Pretraining Implementation Details}
\label{sec:supp_pretraining_implementation_details}

\paragraph{Pretraining Data Mix.}
Table~\ref{tab:supp_pretraining_data_mix} summarizes the data mix we use for all pretraining ablation checkpoints. During pretraining data ablations we ensure that the same mix is held approximately constant. The majority of our scenes come from abstract geometry and synthetic object scans, but we keep the weight of these scenes low in the overall mix due to their low realism and lack of realistic viewpoint and scene diversity.

Table~\ref{tab:supp_pretraining_sequence_lengths} describes the sequence length distribution we use during pretraining. We emphasize lengths of 5--7 to increase the scene diversity per iteration. For efficiency, each iteration uses 1 sequence length across all ranks to ensure each GPU has a consistent input shape.

\begin{table}[t]
\centering
\caption{\textbf{Categorical pretraining sampling distribution.} Percentages report the sampling distribution by category across \methodname's 1.7 million-scene pretraining collection, not the fraction of unique scenes in each category.}
\label{tab:supp_pretraining_data_mix}
\small
\setlength{\tabcolsep}{3pt}
\begin{tabular*}{\columnwidth}{@{\extracolsep{\fill}}lrr@{}}
\toprule
Source group & Synthetic (\%) & Real (\%) \\
\midrule
Indoor environments & 16.50 & 6.54 \\
Driving / roads & 12.71 & 0.95 \\
Urban / street scenes & 12.42 & 2.84 \\
Aerial / air-to-ground & 1.99 & 0.19 \\
Other outdoor scenes & 4.84 & 0.19 \\
Other game worlds & 16.21 & -- \\
General / mixed collections & 5.31 & 15.36 \\
Object-centric & 1.90 & 0.47 \\
Dynamics / interactions & 1.16 & 0.04 \\
Abstract geometry & 0.38 & -- \\
\midrule
\textbf{Total} & \textbf{73.41} & \textbf{26.59} \\
\bottomrule
\end{tabular*}
\end{table}

\begin{table}[]
\centering
\caption{\textbf{Pretraining sequence-length weights.} $S$ is the number of frames and $w_S$ its relative sampling weight.}
\label{tab:supp_pretraining_sequence_lengths}
\footnotesize
\setlength{\tabcolsep}{1pt}
\renewcommand{\arraystretch}{0.9}
\begin{tabular*}{\columnwidth}{@{\extracolsep{\fill}}l*{12}{c}@{}}
\toprule
Length $S$ & $2$ & $3$ & $4$ & $5$ & $6$ & $7$ & $8$ & $9$ & $10$ & $11$ & $12$ & $13$ \\
Weight $w_S$ & \cellcolor{r2rgrey!8.34}0.5 & \cellcolor{r2rgrey!16.66}1.0 & \cellcolor{r2rgrey!33.34}2.0 & \cellcolor{r2rgrey!50}3.0 & \cellcolor{r2rgrey!50}3.0 & \cellcolor{r2rgrey!50}3.0 & \cellcolor{r2rgrey!41.66}2.5 & \cellcolor{r2rgrey!33.34}2.0 & \cellcolor{r2rgrey!25}1.5 & \cellcolor{r2rgrey!20.84}1.25 & \cellcolor{r2rgrey!16.66}1.0 & \cellcolor{r2rgrey!12.5}0.75 \\
\midrule
Length $S$ & $14$ & $15$ & $16$ & $17$ & $18$ & $19$ & $20$ & $21$ & $22$ & $23$ & $24$ & {} \\
Weight $w_S$ & \cellcolor{r2rgrey!12.5}0.75 & \cellcolor{r2rgrey!8.34}0.5 & \cellcolor{r2rgrey!8.34}0.5 & \cellcolor{r2rgrey!6.67}0.4 & \cellcolor{r2rgrey!6.67}0.4 & \cellcolor{r2rgrey!5}0.3 & \cellcolor{r2rgrey!5}0.3 & \cellcolor{r2rgrey!4.17}0.25 & \cellcolor{r2rgrey!4.17}0.25 & \cellcolor{r2rgrey!3.33}0.2 & \cellcolor{r2rgrey!3.33}0.2 & {} \\
\bottomrule
\end{tabular*}
\end{table}

\paragraph{Architecture and Training Details}
Unless otherwise noted, pretrained checkpoints are trained with 240k iterations and a 1536 image batch size with a 5$\%$ warmup cosine learning rate schedule starting at $2\times10^{-4}$ and ending at $10^{-6}$. We use weight decay of 0.05.

We train 3 different sizes of our backbone: 1B, 300M, 100M. We use 24, 12, 12 alternating attention blocks with embedding dimensions of 1024, 768, 384, respectively. All backbones are initialized with DINOv3 pretrained checkpoints and the whole backbone is trained with a uniform learning rate.

Our backbone architecture largely follows VGGT-$\Omega$'s~\cite{wang2026vggtomega} except as described in our dense guided matching sections, we include a small RGB CNN branch alongside our DINOv3 encoder to provide our pairwise match decoder a more direct path to the source imagery.

The RGB CNN branch is a lightweight three-scale U-Net~\cite{unet_arch} with approximately 0.9M parameters, using 32/64/128 channels at full, half, and quarter resolution, respectively. It uses residual blocks, bilinear upsampling, and encoder–decoder skip connections, producing a 64-channel full-resolution feature map with an approximately 70-pixel receptive field. At each anchor and query location, these features are concatenated with the 128-channel DPT matching features before pairwise MLP scoring.
\section{148 Scenes Creation Details}
\label{sec:supp_148_scenes_creation_details}

\textit{148 Scenes} combines ten public benchmarks: ETH3D~\cite{schoeps2017cvpr}, LaMAR~\cite{sarlin2022lamarbenchmarkinglocalizationmapping}, LaMAria~\cite{Krishnan_2025_ICCV}, CroCoDL~\cite{crocodl}, VBR~\cite{brizi2024vbrvisionbenchmarkrome}, EuRoC~\cite{euroc}, SMERF~\cite{duckworth2024smerf}, Tanks \& Temples~\cite{Knapitsch2017TanksandTemples}, NRGBD~\cite{Azinovic_2022_CVPR}, and Seven Scenes~\cite{seven_scenes}.

We choose these 10 benchmarks to cover a mix of indoor and outdoor scenes across multiple camera types and illuminations.

From these scenes, we create two-view and ten-view test sets consisting of wide-baseline covisible sets of positive frames and hard-mined sets of negative frames. Our two-view test sets' positive frames allow us to check both two-view pose estimation quality and pairwise visual disambiguation performance.
Our ten-view test sets contain 75$\%$ outlier frames from 3 negative scenes, allowing us to test both pose estimation and outlier rejection performance.

Table~\ref{tab:supp_148_scenes_composition} describes the composition of our two-view test set.
\begin{table}[]
\centering
\caption{\textbf{148 Scenes pair contributions by source.} Intra-scene negatives are only selected on a subset of datasets where trajectory size is large enough to ensure at least 20m of separation. We drop the positives from LaMAria due failed covisibility extraction.}
\label{tab:supp_148_scenes_composition}
\small
\setlength{\tabcolsep}{3pt}
\begin{tabular}{@{}p{0.45\linewidth}rrrr@{}}
\toprule
& \multicolumn{4}{c}{Pair contributions} \\
\cmidrule(lr){2-5}
Source & Pos. & \shortstack{Intra-\\neg.} & \shortstack{Cross-\\neg.} & Total \\
\midrule
CroCoDL~\cite{crocodl} & 150 & 150 & 82 & 382 \\
LaMAR~\cite{sarlin2022lamarbenchmarkinglocalizationmapping} & 150 & 150 & 80 & 380 \\
VBR~\cite{brizi2024vbrvisionbenchmarkrome} & 150 & 150 & 82 & 382 \\
LaMAria~\cite{Krishnan_2025_ICCV} & 0 & 150 & 82 & 232 \\
ETH3D~\cite{schoeps2017cvpr} & 150 & 0 & 82 & 232 \\
ETH3D test~\cite{schoeps2017cvpr} & 150 & 0 & 82 & 232 \\
EuRoC~\cite{euroc} & 150 & 0 & 82 & 232 \\
Seven Scenes~\cite{seven_scenes} & 150 & 0 & 82 & 232 \\
SMERF~\cite{duckworth2024smerf} & 150 & 0 & 82 & 232 \\
Tanks \& Temples~\cite{Knapitsch2017TanksandTemples} & 150 & 0 & 82 & 232 \\
NRGBD~\cite{Azinovic_2022_CVPR} & 150 & 0 & 82 & 232 \\
\midrule
\textbf{Total} & \textbf{1,500} & \textbf{600} & \textbf{900} & \textbf{3,000} \\
\bottomrule
\end{tabular}
\end{table}

\paragraph{Covisibility extraction.}

We first extract covisibility for all frames in all scenes. For the subset of our source data containing GT depth, we use the same covisibility extraction logic described in Sec.~\ref{subsubsec:frame_sampling}.
For the remaining datasets, we use a two-step process to determine if any two images are covisible. First, we compute if the frames are possibly covisible via a frustum overlap check. If the two frames may be covisible, we run MapAnything~\cite{keetha2026mapanything} to extract a predicted depth and relative pose. If the relative-pose AUC against GT is sufficiently high, we treat the predicted depth as if it were GT depth and compute covisibility.

This gives us a covisibility graph for all frames from which we can use our existing frame sampling strategy to create two-view and ten-view frame sets.

\paragraph{Negative frames.}

We hard-mine visually similar negative candidates with MegaLoc~\cite{berton2025megalocretrievalplace}.
Our negative candidate frames come from two different sources: intra-scene and cross-scene. For intra-scene negatives, we ensure that candidate frames are looking away from each other and are at least 20 meters away from the seed frame. Intra-scene negatives are only mined for our two-view evaluation. 

\paragraph{Ten-view variant.}
Each mixed-scene case combines 4 chains of 10 covisible frames (40 frames per case): 1 chain from a positive scene and 3 from hard-mined negative scenes. We additionally include 472 positive-only 10-frame test cases used in our dense guided matching evaluation. We do this to get enough signal from the subset of datasets with GT depth required to measure matching accuracy.

Note that we found Tanks \& Temples's Courthouse and Temple scenes contain incorrect pose GT and exclude them from our evaluations.

\section{VisymScenes Test-Set Sanitization}
\label{sec:supp_visym_sanitization}

We audit the published VisymScenes test pairs released with Doppelgangers++~\cite{xiangli2025doppelgangers} to identify labels inconsistent with visible overlap. A positive pair should observe common physical surfaces; proximity, a shared site identifier, or visually similar structures alone is insufficient.

\begin{figure*}[]
\centering
\includegraphics[width=\textwidth]{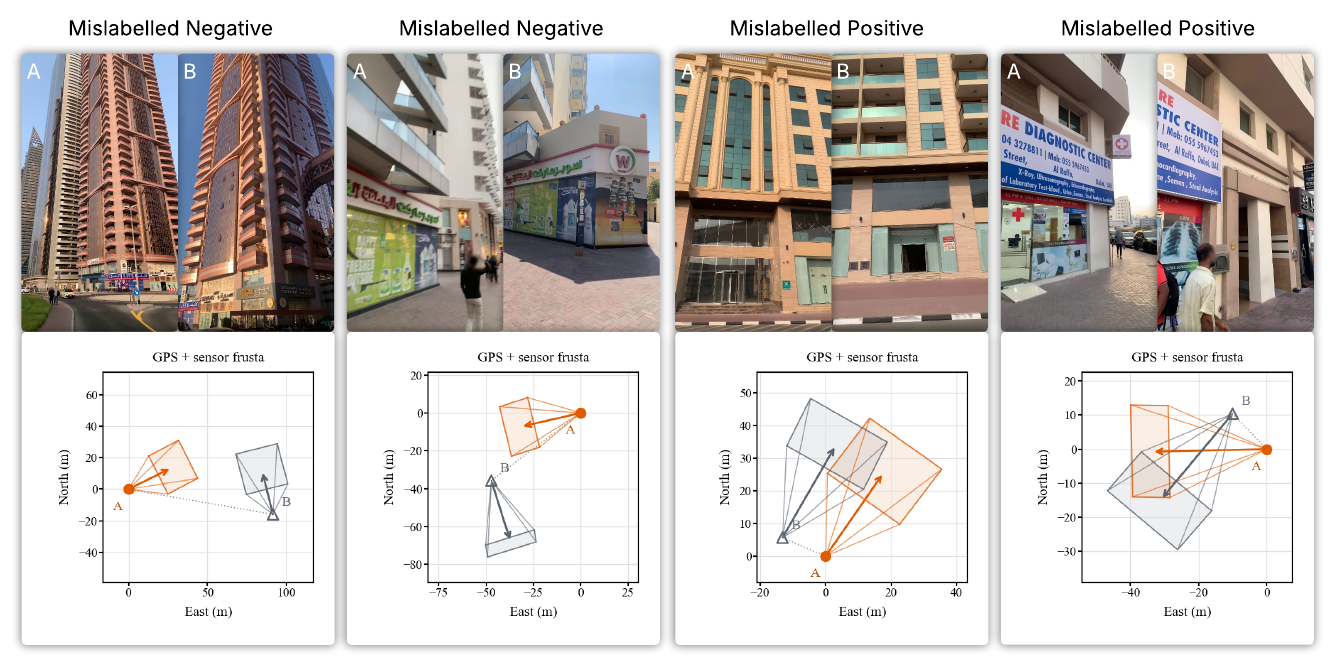}
\caption{\textbf{VisymScenes label-audit examples.} Selected removed pairs with their original label types. The left two pairs were originally negative despite visible overlap; the right two were originally positive despite lacking overlap. Below each photo pair, top-down panels show reported GPS positions and sensor-derived viewing frusta.}
\label{fig:supp_visym_bad_labels}
\end{figure*}

\paragraph{Review protocol.}
We run MapAnything~\cite{keetha2026mapanything} on all test pairs and compare its regressed relative yaw with the difference between the recorded GPS headings. We use MegaLoc~\cite{berton2025megalocretrievalplace} to rank candidates for review, checking the most suspicious cases first. Positive and negative pairs are visually inspected for shared surfaces, including wide-baseline overlap, opposite sides of a building, and duplicated structures. These rankings guide human inspection. Figure~\ref{fig:supp_visym_bad_labels} shows selected examples with their reported GPS positions.

\paragraph{Removed pairs.}

In total, we remove $461$ pairs, $34$ positives and $427$ negatives. The retained test set contains $2{,}719$ pairs. All VisymScenes evaluations reported in this paper use this same sanitized set; retained pairs keep their original labels. We observe that a large number of removals come from far, but covisible frames. In these cases, we often see a distant structure in both frames. The next largest source of removals comes from inaccurate GPS ground truth suggesting frames have no frustum overlap. Nearly all removals come from a city scene where GPS accuracy suffers. 

In Fig.~\ref{fig:supp_visym_bad_labels}, we show 4 dropped samples and their corresponding GPS ground truth.

\section{Evaluation Implementation Details}
\label{sec:supp_evaluation_implementation_details}

\paragraph{Shared evaluation inputs.}
We preprocess frames once per stage, giving methods the same input pixels for fairness. Visual disambiguation and dedicated outlier scoring use $512\times512$ square crops. Matching and reconstruction use aspect-preserving frames with a similar pixel count of approximately $512^2$, with all frames in a case cropped to the reference frame's aspect ratio.

\paragraph{Visual disambiguation.}
\methodname scores a pair in one two-frame forward pass, using frame~1's same-scene probability. AP and ROC AUC pool all test pairs. Clustering averages both ordered affinities before thresholding connected components. AMI uses arithmetic normalization, computed per IMC dataset or 148 Scenes test case and then averaged; we maximize this average over one global threshold sweep per method. Multi-view clustering evaluates each reference once with all frames in context.

\paragraph{Dense matching.}
Our evaluation uses the positive pairs from our two-view test set and the 472 positive-only ten-view sets with noted exclusions. We use common COLMAP settings, estimated intrinsics, and relaxed initialization across all methods. Guided BA follows Section~\ref{sec:supp_guided_matching_and_ba_setup}.

EPE@25 keeps each method's most confident $25\%$ of anchors per pair: \methodname uses match probability times $P(e_{\mathrm{px}}<3)$, RoMa v2 uses $-\sqrt{\det\Sigma}$, MV-RoMa uses certainty, and FlexGlue uses its predicted match confidence. Errors are averaged across scenes containing GT depth from which we extract covisibility GT.

\paragraph{Pose metrics and registration.}
We report AUC for all pose metrics. When a frame is not registered, it contributes a $180^{\circ}$ error, ensuring that a method is penalized for failing to register a frame. If a method produces multiple reconstructions, we select the reconstruction with the most same-scene frames.

\begin{table*}[]
\centering
\caption{\textbf{S3D retraining results.} Each baseline is tested with our training choices and an adapted published recipe. We report pairwise visual disambiguation results for each recipe.}
\label{tab:supp_dgpp_xdg_retraining_results}
\small
\begin{tabular}{@{}llllcccc@{}}
\toprule
Method / & Optimizer / & Preprocessing & Augmentation & \multicolumn{2}{c}{148 Scenes} & \multicolumn{2}{c}{Sanitized Visym} \\
\cmidrule(lr){5-6} \cmidrule(lr){7-8}
Recipe & Focal loss & & & & ROC & & ROC \\
 & & & & AP & AUC & AP & AUC \\
\midrule
DG++ / Ours & $\beta_2=0.95$ & Aspect-sampled center crops & Jitter, blur, grayscale, & 0.914 & 0.900 & 0.982 & 0.974 \\
& $\alpha=0.5$ & with isotropic resize & noise, no pair swap \\
DG++ / Orig. & $\beta_2=0.95$ & Five landscape shapes & Independent & 0.916 & 0.900 & 0.985 & 0.977 \\
& $\gamma=1$, no $\alpha$ & with isotropic letterbox & color jitter \\
\midrule
XDG / Ours & $\beta_2=0.999$ & Aspect-sampled center crops & Jitter, blur, grayscale, & 0.868 & 0.861 & 0.983 & 0.977 \\
& $\gamma=1$, no $\alpha$ & with isotropic resize & noise, no pair swap \\
XDG / Orig. & $\beta_2=0.999$ & Seven shapes & Pair swap ($p=0.5$), & 0.906 & 0.888 & 0.983 & 0.979 \\
& $\gamma=1$, no $\alpha$ & with whole-frame stretch & no other aug. \\
\bottomrule
\end{tabular}
\par\vspace{3pt}
\begin{minipage}{\textwidth}
\footnotesize
\textit{Shared settings:} S3D only; $96$ pairs per step; $5{,}000$ training steps; AdamW with $\beta_1=0.9$ and weight decay $0.05$; $250$-step linear warmup, then cosine learning-rate decay from $10^{-4}$ to $10^{-6}$.
\end{minipage}
\end{table*}

\paragraph{Robust reconstruction and filtering.}
We score the $131$ ten-view test set with noted exclusions using a two-pass approach. In the first pass, we run the chosen outlier rejection method with a global threshold tuned to achieve the desired recall target. We then take the remaining inlier set, run the chosen reconstruction method on it, and finally score its same-scene frames with AUC.

The one exception is GLUEMAP+XDG~\cite{chen2026xdgacceleratedvisualdisambiguation} which uses its own built-in disambiguation mechanism.

\paragraph{Runtime scope.}
Clustering and robust reconstruction runtimes are measured as the average per-case runtime on our 40-frame reconstruction samples with outliers. We evaluate all methods on a single NVIDIA A100 GPU.
For all methods, the batch size is tuned to maximize throughput.
For methods like DG++ and XDG which predict symmetric scores, we only compute the upper triangle of the full affinity matrix to take advantage of this compute-saving characteristic.

\section{DG++ and XDG Retraining}
\label{sec:supp_dgpp_xdg_training_recipes}

\paragraph{Comparison protocol.}
To give DG++~\cite{xiangli2025doppelgangers} and XDG~\cite{chen2026xdgacceleratedvisualdisambiguation} a fair comparison, we test each baseline with our training choices and with an adaptation of its published recipe suitable for our post-training data. All four runs use Structured3D (S3D)~\cite{Structured3D} only, with balanced same-scene positive and cross-scene negative pairs, the same global batch, and the same training budget and learning-rate schedule.

\paragraph{Recipe comparisons.}
Both DG++ runs freeze MASt3R and train randomly initialized classification heads. Both XDG runs freeze DA3-Base and train LoRA adapters, the camera token, fusion MLP, and classification head. Within each method, we retain its published optimizer settings and test our preprocessing/augmentation against its published choices; DG++ also compares our focal-alpha setting with its unweighted focal loss. 

Table~\ref{tab:supp_dgpp_xdg_retraining_results} puts these settings beside the results. We see that the published recipes perform best for both baselines, so we use these checkpoints for all evaluations.

\section{Guided Matching Algorithm and BA Setup}
\label{sec:supp_guided_matching_and_ba_setup}

\subsection{Anchors and Covisible Neighbors}
\label{sec:supp_guided_anchors}
Starting from one \methodname prediction, we use the estimated cameras and depth to guide matching. Anchor candidates lie on a regular $8$-pixel grid, starting $4$ pixels from the image boundary. We retain candidates whose predicted relative depth uncertainty $\sigma/d$ is below $0.1$. If fewer than $25\%$ of a frame's candidates pass, we instead retain the $25\%$ with the lowest uncertainty, so uncertain frames still contribute anchors. We estimate shared visibility by projecting these anchors into other frames and checking depth agreement.

\begin{table*}[]
\centering
\caption{\textbf{148 Scenes ten-view pose accuracy by dataset.} AUC@3$^\circ$ and AUC@30$^\circ$ are reported in separate columns; higher is better. \besttext{Best}, \secondtext{second~best}, and \thirdtext{third~best} are highlighted.}
\label{tab:supp_clean_reconstruction_by_dataset}
\footnotesize
\setlength{\tabcolsep}{3.0pt}
\resizebox{\textwidth}{!}{%
\begin{tabular}{l*{20}{c}}
\toprule
\multirow{2}{*}{Method} & \multicolumn{2}{c}{\makecell{CroCoDL\\\cite{crocodl}}} & \multicolumn{2}{c}{\makecell{ETH3D\\\cite{schoeps2017cvpr}}} & \multicolumn{2}{c}{\makecell{ETH3D\\(test)~\cite{schoeps2017cvpr}}} & \multicolumn{2}{c}{\makecell{EuRoC\\\cite{euroc}}} & \multicolumn{2}{c}{\makecell{LaMAR\\\cite{sarlin2022lamarbenchmarkinglocalizationmapping}}} & \multicolumn{2}{c}{\makecell{7 Scenes\\\cite{seven_scenes}}} & \multicolumn{2}{c}{\makecell{SMERF\\\cite{duckworth2024smerf}}} & \multicolumn{2}{c}{\makecell{VBR\\\cite{brizi2024vbrvisionbenchmarkrome}}} & \multicolumn{2}{c}{\makecell{Tanks \&\\Temples~\cite{Knapitsch2017TanksandTemples}}} & \multicolumn{2}{c}{\makecell{NRGBD\\\cite{Azinovic_2022_CVPR}}} \\
\cmidrule(lr){2-3} \cmidrule(lr){4-5} \cmidrule(lr){6-7} \cmidrule(lr){8-9} \cmidrule(lr){10-11} \cmidrule(lr){12-13} \cmidrule(lr){14-15} \cmidrule(lr){16-17} \cmidrule(lr){18-19} \cmidrule(lr){20-21}
 & $3^\circ$ & $30^\circ$ & $3^\circ$ & $30^\circ$ & $3^\circ$ & $30^\circ$ & $3^\circ$ & $30^\circ$ & $3^\circ$ & $30^\circ$ & $3^\circ$ & $30^\circ$ & $3^\circ$ & $30^\circ$ & $3^\circ$ & $30^\circ$ & $3^\circ$ & $30^\circ$ & $3^\circ$ & $30^\circ$ \\
\midrule
VGGT & 0.7 & 24.1 & 29.5 & 70.5 & 28.9 & 69.6 & 23.5 & 68.5 & 0.7 & 23.3 & \third{50.8} & \third{86.9} & 43.5 & 91.6 & 51.7 & 94.3 & 61.8 & \second{89.7} & 71.1 & \third{95.5} \\
VGGT-$\Omega$ & 6.3 & 35.1 & \best{75.5} & \best{96.6} & \third{60.1} & \second{88.4} & \best{40.3} & \best{84.6} & \third{10.6} & \third{44.2} & 23.8 & 82.8 & \third{60.9} & 93.2 & \best{71.5} & \best{96.8} & \best{78.2} & \best{94.1} & \best{84.4} & \best{97.9} \\
\midrule
\makecell[l]{GLUEMAP\\(XDG)} & 5.4 & \third{37.6} & \second{72.4} & \second{93.3} & \second{68.0} & \third{87.9} & 15.2 & \third{78.8} & 3.0 & 34.2 & 44.7 & 86.4 & \second{79.1} & \second{97.1} & 51.3 & 94.9 & \third{65.6} & 82.2 & \third{82.8} & \second{97.0} \\
\makecell[l]{FlexGlue\\+ COLMAP} & \best{21.9} & 32.0 & 39.8 & 49.5 & 39.5 & 51.4 & 27.0 & 51.8 & \best{15.9} & 25.8 & 42.6 & 76.8 & 54.0 & 72.1 & 19.5 & 32.8 & 58.5 & 65.7 & 60.1 & 72.1 \\
\midrule
\methodname (ours) & \second{7.8} & \best{47.8} & 48.1 & 88.9 & 46.1 & 86.8 & \third{28.6} & 76.5 & \third{10.6} & \second{47.7} & \second{51.3} & \second{90.3} & 60.2 & \third{95.0} & \second{68.6} & \second{96.6} & 56.3 & 82.1 & 70.6 & 93.4 \\
\quad + BA & \third{6.5} & \second{44.9} & \third{65.5} & \third{93.2} & \best{72.9} & \best{93.4} & \second{38.9} & \second{79.0} & \second{15.6} & \best{48.5} & \best{64.2} & \best{93.8} & \best{85.9} & \best{98.6} & \third{67.8} & \third{96.1} & \second{73.5} & \third{84.6} & \second{83.2} & \third{95.5} \\
\bottomrule
\end{tabular}%
}
\end{table*}

\subsection{Guided Matching and Filtering}
\label{sec:supp_guided_match_filters}
For each anchor, the current geometry predicts its correspondence in a neighboring frame. To accommodate reprojection error, we search a window extending $\pm24$ pixels around this projection using \methodname's dense matching features, then refine the best candidate to subpixel accuracy.

For anchor $j$ from source frame $a$, refinement provides a target position $x_{jb}$ in frame $b$ and a predicted covariance $\widehat{\Sigma}_{jb}=L_{jb}L_{jb}^{\top}$. Before BA, we add an isotropic variance floor:
\begin{equation*}
    \Sigma_{jb}=\widehat{\Sigma}_{jb}+\sigma_0^2 I,
    \qquad \sigma_0^2=0.1\,\mathrm{px}^2.
\end{equation*}
We use $C_{jb}=\operatorname{chol}(\Sigma_{jb})$ to whiten the reprojection residual.

Matches must pass geometric validity checks and fixed confidence, precision, ambiguity, and consistency thresholds. Both forward and reverse refinement queries must have match probability above $0.8$, and refined offsets must be below $2.5$ pixels. We require predicted largest-axis standard deviation below $1.5$ pixels, a best-candidate logit at least $1$ above any candidate at least $6$ pixels away, and forward--reverse cycle error below $0.5$ pixels.

\begin{table}[t]
\centering
\small
\setlength{\tabcolsep}{3pt}
\begin{tabular}{@{}llrr@{}}
\toprule
\textbf{Setting (default)} & \textbf{Value} & \shortstack{\textbf{AUC}\\$3^\circ\uparrow$} & \shortstack{\textbf{AUC}\\$30^\circ\uparrow$} \\
\midrule
\multicolumn{2}{@{}l}{Feed-forward (no BA)} & 46.1 & 78.9 \\
\multicolumn{2}{@{}l}{\textbf{Reported configuration}} & \textbf{59.8} & \textbf{82.3} \\
\midrule
\multicolumn{4}{@{}l}{\textit{Matching and BA}} \\
\multirow{2}{*}{Passes (3)} & 1 & 58.7 & 81.6 \\
 & 2 & 59.4 & 82.0 \\
\multirow{2}{*}{Search window ($\pm24$ px)} & $\pm12$ px & 59.6 & 81.8 \\
 & $\pm36$ px & 60.0 & 82.2 \\
\multirow{2}{*}{Huber threshold (2)} & 1 & 59.7 & 82.3 \\
 & 4 & 59.4 & 82.1 \\
\midrule
\multicolumn{4}{@{}l}{\textit{Match acceptance}} \\
Acceptance tests (on) & Off & 56.9 & 80.9 \\
\multirow{3}{*}{Uniqueness margin ($\geq1$)} & Off & 58.7 & 81.7 \\
 & $\geq2$ & 59.5 & 82.0 \\
 & $\geq4$ & 57.7 & 81.2 \\
\multirow{2}{*}{Match prob. ($>0.8$)} & $>0.7$ & 59.8 & 81.9 \\
 & $>0.9$ & 59.6 & 81.6 \\
Pred. std. ($<1.5$ px) & $<1.0$ px & 59.2 & 81.8 \\
\multirow{2}{*}{Cycle error ($<0.5$ px)} & $<0.25$ px & 59.6 & 82.3 \\
 & $<1.0$ px & 59.9 & 82.2 \\
\bottomrule
\end{tabular}
\caption{\textbf{Guided BA ablations.} We report AUC on 129 development cases used to tune our guided BA algorithm.}
\label{tab:guided_ba_ablation_dev}
\end{table}

\paragraph{Parameter Selection.}
The filtering thresholds were tuned on development cases distinct from those used in the robust reconstruction evaluation (Table~\ref{tab:robust_feedforward_reconstruction}). We keep the selected settings fixed during evaluation. Table~\ref{tab:guided_ba_ablation_dev} reports sensitivity to the matching, BA, and acceptance settings on these $129$ development cases, macro-averaged over ten datasets.

\subsection{Uncertainty-Weighted Bundle Adjustment}
\label{sec:supp_guided_ba_objective}
BA jointly refines camera poses and anchor depths. Each anchor lies on its source-camera ray, with positive depth $d_j=\exp(\lambda_j)$; we update its log-depth $\lambda_j$ additively. Camera rotation and translation updates are parameterized as $\mathfrak{so}(3)$ and $\mathbb{R}^3$.

Let $\hat x_{jb}$ be the anchor's reprojection under the current geometry. We whiten its error using the match covariance factor defined above:
\begin{equation}
    r_{jb}=C_{jb}^{-1}(\hat x_{jb}-x_{jb}).
\end{equation}
This scales errors by their predicted uncertainty, so less-precise matches have less influence. The objective combines a robust matching loss with depth and rotation priors:
\begin{equation}
\label{eq:supp_guided_ba_cost}
\begin{aligned}
 E={}&\sum_{(j,b)}w_{ab}\,\rho_H(\|r_{jb}\|_2)\\
 &+E_{\mathrm{depth}}+E_{\mathrm{rotation}}.
\end{aligned}
\end{equation}
The Huber loss $\rho_H$ uses a threshold of $2$ in whitened residual units, reducing the influence of observations inconsistent with their predicted uncertainty.

For each directed pair $(a,b)$, the shared observation weight $w_{ab}$ is 1.0 for up to $50$ observations, and otherwise $50$ divided by the observation count. This caps the pair's total weight without discarding matches.

The depth term $E_{\mathrm{depth}}$ penalizes deviations from the corrected log-depth entering each pass, using a prior standard deviation of $\sigma/d$ clipped to $[0.01,0.1]$. Its reference therefore updates between passes. This constrains confident anchors more strongly while allowing uncertain depths to move, and helps keep model scale consistent during optimization.

In contrast, the rotation term $E_{\mathrm{rotation}}$ remains anchored to the original feed-forward rotations throughout, penalizing squared small-angle deviations with an angular standard deviation of $0.5^\circ$. This term helps keep the problem well constrained when we have few matches.

We keep focal lengths and one reference camera pose fixed. Translations are also fixed when the median predicted baseline is below $5\%$ of the median predicted depth. Each pass performs an initial optimization, removes observations with whitened residual norm above $5$, and refits.

\subsection{Re-Matching and Fallback}
The refined cameras guide the next matching pass. Sparse anchor-depth corrections are smoothed into a dense multiplicative depth update, allowing subsequent searches to use the improved geometry.

We run three passes, reusing the same matching features and relative depth uncertainties throughout. If a pass finds no matches or refinement fails, we stop and retain the last successful geometry, falling back to the initial prediction if none succeeded.
Algorithm~\ref{tab:supp_guided_ba_pseudocode} summarizes the loop.

\begin{algorithm}
\centering
\caption{\textbf{Guided matching and BA core loop.}}
\label{tab:supp_guided_ba_pseudocode}
\small
\setlength{\tabcolsep}{4pt}
\begin{tabular}{p{0.95\linewidth}}
\toprule
Initialize geometry and cache features from one prediction. \\
\textbf{Repeat} for three matching--BA passes: \\
\quad Select anchors and covisible neighbors. \\
\quad Find and filter guided matches. \\
\quad \textbf{If} no matches remain, \textbf{stop}. \\
\quad Solve BA. \\
\quad Reject outliers and refit; \textbf{stop} on failure. \\
\quad Update guidance depth and retain successful geometry. \\
\textbf{Return} the last successful geometry. \\
\bottomrule
\end{tabular}
\end{algorithm}

\begin{table}[]
\centering
\caption{\textbf{Mean EPE@25 by GT overlap.} EPE@25 is the mean endpoint error (px) over the top $25\%$ of matches per frame pair, ranked by each method's own confidence; lower is better. \besttext{Best}, \secondtext{second~best}, and \thirdtext{third~best} values are highlighted within each bucket.}
\label{tab:supp_matching_by_overlap}
\small
\setlength{\tabcolsep}{3pt}
\resizebox{\columnwidth}{!}{%
\begin{tabular}{lcccc}
\toprule
Method & \multicolumn{4}{c}{GT overlap $o$} \\
\cmidrule(lr){2-5}
 & $o < 0.1$ & $0.1$--$0.2$ & $0.2$--$0.5$ & $o \geq 0.5$ \\
\midrule
MV-RoMa (pairwise) & 51.0 & 24.8 & 11.1 & 3.11 \\
MV-RoMa (multiview) & 54.9 & 24.1 & 11.0 & 3.10 \\
RoMa v2 & \third{10.3} & \second{4.40} & \second{2.45} & \second{1.08} \\
FlexGlue & \second{9.33} & 4.77 & \best{2.29} & \best{0.99} \\
\midrule
\methodname (pairwise) & 11.0 & \third{4.49} & \third{2.59} & \third{1.16} \\
\methodname (multiview) & \best{6.54} & \best{3.71} & 2.92 & 1.21 \\
\bottomrule
\end{tabular}%
}
\end{table}

\subsection{Results Discussion}
Table~\ref{tab:supp_clean_reconstruction_by_dataset} reports per-dataset results on the $129$ MegaLoc-hard cases with no outlier frames. Guided BA improves both pose AUC metrics on eight of the ten dataset groups, with small regressions on CroCoDL and VBR, represented by four and seven cases, respectively.

\paragraph{Pairwise accuracy and multi-view context.}
Table~\ref{tab:supp_matching_by_overlap} evaluates the accuracy of pairwise matches in our ten-view reconstructions at different overlap thresholds. We evaluate \methodname against MV-RoMa, RoMa v2, and FlexGlue in both its pairwise and multi-view configuration where we see that \methodname's low-overlap EPE@25 improves by 40$\%$. We also see that this comes with a smaller regression in high overlap matching error.

While RoMa v2 and FlexGlue produce more accurate matches at higher overlap, both struggle more in the low-overlap domain relative to \methodname. This demonstrates the benefit of multi-view context for the task of dense matching.

\section{Zero-shot Scaling}
\label{sec:supp_zero_shot_scaling}

\begin{figure}[]
\centering
\includegraphics[width=\columnwidth]{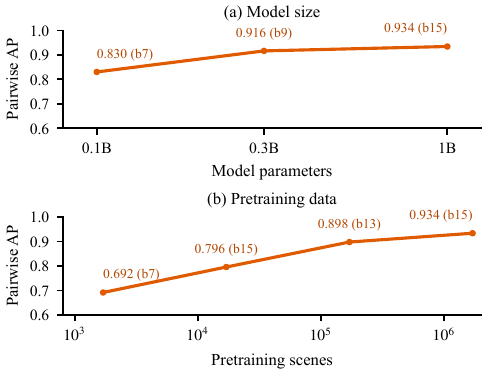}
\caption{\textbf{Zero-shot scaling on 148 Scenes.} Pairwise visual-disambiguation AP from raw camera/register-token dot products. All models are trained with approximately the same number of tokens. Pretraining follows the implementation described in Sec.~\ref{sec:supp_pretraining_implementation_details}. Parentheses indicate the zero-based alternating-attention block selected for peak pairwise AP on 148 Scenes.}
\label{fig:supp_zero_shot_scaling}
\end{figure}

Fig.~\ref{fig:supp_zero_shot_scaling} shows that peak-block
zero-shot pairwise AP improves with both model capacity and
pretraining data, consistent with the scaling trends in
Fig.~\ref{fig:scaling-plots}. These results suggest stronger visual-disambiguation
signals in the camera and register tokens before same-scene
post-training.

For the full-data 1B reference, pairwise AP peaks at block 15;
the AP-maximizing block varies across the other checkpoints.

\begin{figure*}[t]
\centering
\includegraphics[width=\textwidth]{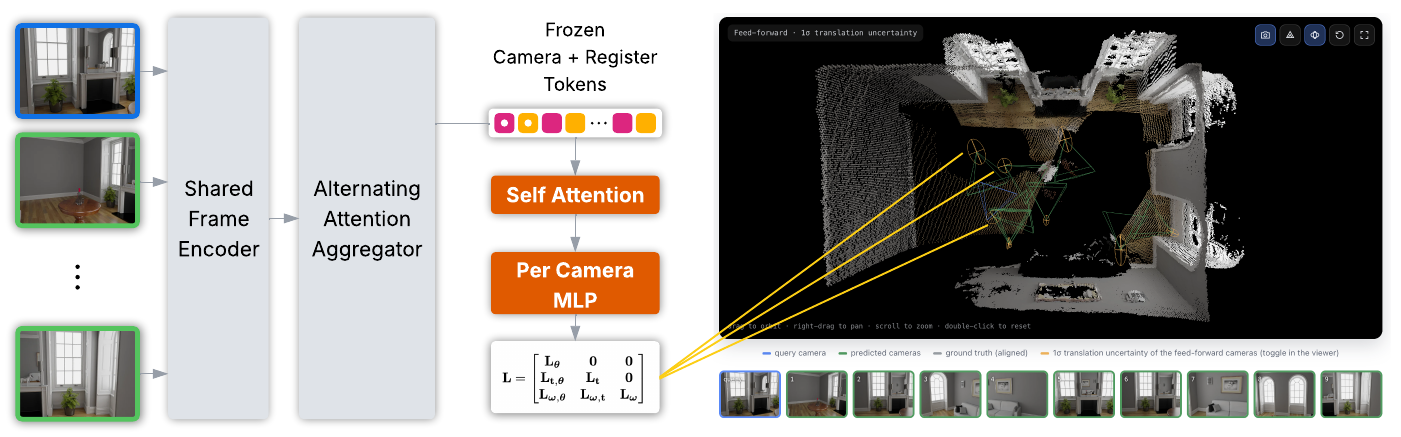}
\caption{\textbf{Camera confidence head and uncertainty visualization.} A learned confidence head reads frozen camera/register tokens and predicts a Cholesky factor $\mathbf{L}$, defining the eight-dimensional camera covariance $\boldsymbol{\Sigma}=\mathbf{L}\mathbf{L}^{\top}$ around the frozen pretrained camera estimates. Right: qualitative visualization of predicted camera uncertainty where translation uncertainty tends to be along the camera axis. Orange blocks are trained.}
\label{fig:supp_aleatoric_uncertainty_visualization}
\end{figure*}

\FloatBarrier

\section{Aleatoric Uncertainty and Visual Disambiguation}
\label{sec:supp_aleatoric_uncertainty}

In addition to zero-shot analysis, we investigate whether training a camera confidence head on top of our model can act as an alternative to our same-scene classifier.
The idea here is that low-confidence relative camera geometries can also be filtered out from \methodname's output; this can be used in conjunction with or separate from the same-scene score.
Camera confidence regression is also generally useful in downstream reconstruction tasks, where it can be used to supply weighted pose graph optimization terms.

Unlike the same-scene classifier, data for post-training a confidence head does not require any negative scenes.
This makes collection of training data much simpler as no negative mining is required.
The confidence head is visualized in Fig.~\ref{fig:supp_aleatoric_uncertainty_visualization}.

\subsection{Camera Confidence Head}
\label{subsubsec:camera_confidence}
We fit a camera uncertainty head around the frozen pretrained camera estimates, predicting an eight-dimensional Gaussian with an $8\times8$ covariance. We train this head on our entire pretraining data mix with a new seed for 50k iterations and a $2\times10^{-4}$ peak learning rate with a cosine schedule.

The camera confidence head follows largely the same architecture as the same-scene classifier, but its final MLP predicts the lower-triangular parameters of a covariance factor instead of same-scene logits.

\paragraph{Covariance Assembly.}
Let $\mathbf{L} \in \mathbb{R}^{8 \times 8}$ be the predicted lower-triangular factor:
\begin{equation}
    \mathbf{L} = \begin{bmatrix}
    \mathbf{L}_{\boldsymbol{\theta}} & \mathbf{0} & \mathbf{0} \\
    \mathbf{L}_{\mathbf{t},\boldsymbol{\theta}} & \mathbf{L}_{\mathbf{t}} & \mathbf{0} \\
    \mathbf{L}_{\boldsymbol{\omega},\boldsymbol{\theta}} & \mathbf{L}_{\boldsymbol{\omega},\mathbf{t}} & \mathbf{L}_{\boldsymbol{\omega}}
    \end{bmatrix}
\end{equation}
The diagonal blocks $\mathbf{L}_{\boldsymbol{\theta}} \in \mathbb{R}^{2 \times 2}$, $\mathbf{L}_{\mathbf{t}} \in \mathbb{R}^{3 \times 3}$, and $\mathbf{L}_{\boldsymbol{\omega}} \in \mathbb{R}^{3 \times 3}$ are lower triangular. 

The full covariance matrix $\boldsymbol{\Sigma}$ is assembled with a diagonal uncertainty floor for numerical stability:
\begin{equation}
  \boldsymbol{\Sigma} = \mathbf{L}\mathbf{L}^\top + \operatorname{diag}\!\big(\boldsymbol{\sigma}_{\min}^2\big),
\end{equation}
with $\boldsymbol{\sigma}_{\min}$ set to the 10th percentile of the training residuals
($\sigma_{\theta}{=}\,4\!\times\!10^{-3}$\,rad, $\sigma_{t}{=}\,10^{-3}$,
$\sigma_{\omega}{=}\,5\!\times\!10^{-4}$\,rad for field of view, translation, and rotation).
This parameterization ensures that $\boldsymbol{\Sigma}$ is positive definite and therefore a valid covariance matrix.

\subsection{Camera Confidence Loss}

\paragraph{Error Definition.}
The error state $\delta \mathbf{x} \in \mathbb{R}^8$ contains intrinsic field-of-view angles, translation, and rotation:
\begin{equation}
    \delta \mathbf{x} = \begin{bmatrix}
    \delta \boldsymbol{\theta} \\
    \delta \mathbf{t} \\
    \delta \boldsymbol{\omega}
    \end{bmatrix}
\end{equation}
Here $\delta\boldsymbol{\theta}=[\delta\theta_x,\delta\theta_y]^T$ denotes horizontal and vertical field-of-view angle errors in radians, not pixel focal-length errors. Translation errors $\delta\mathbf{t}=[\delta t_x,\delta t_y,\delta t_z]^T$ are in scene-normalized units; rotation errors $\delta\boldsymbol{\omega}=[\delta\omega_x,\delta\omega_y,\delta\omega_z]^T$ are tangent coordinates in radians.

\paragraph{Rotation Parameterization in $\mathfrak{so}(3)$.}
We use the local tangent space (Lie algebra $\mathfrak{so}(3)$) for our rotation uncertainty parameterization. Given a predicted rotation matrix $\hat{\mathbf{R}} \in SO(3)$, the true rotation $\mathbf{R}$ is composed via the exponential map:
\begin{equation}
    \mathbf{R} = \hat{\mathbf{R}} \exp(\delta \boldsymbol{\omega}^\wedge)
\end{equation}
where $(\cdot)^\wedge : \mathbb{R}^3 \to \mathfrak{so}(3)$ maps the angle-axis error vector to its skew-symmetric matrix.

\paragraph{Energy Score.}
Our camera confidence loss uses the energy score~\cite{Gneiting2007StrictlyPS}, a multivariate generalization of CRPS, estimated with $128$ random samples:
\begin{equation}
    \mathcal{L}_{\text{conf}} = \frac{1}{|\mathcal{V}|}\sum_{i \in \mathcal{V}} \mathrm{ES}\!\left(\mathcal{N}(\mathbf{0},\, \boldsymbol{\Sigma}_i),\ \mathbf{r}_i\right),
\end{equation}
where $\mathbf{r}_i = \delta\mathbf{x}_i \in \mathbb{R}^8$ is the eight-dimensional camera error state defined above, and $\mathcal{V}$ contains same-scene frames $i \ge 1$ in samples with a reliable scene scale. We found that the energy score led to more stable gradients than a negative log likelihood in our experiments. Similarly to our findings for the same-scene classifier, we found it is important to not supervise frame 0 where the predicted camera is always approximately identity.

\subsection{Result Discussion}
\label{subsec:aleatoric_result_discussion}
\begin{table}[]
\centering
\caption{\textbf{Visual disambiguation via camera confidence.} We compare the average precision of our camera confidence proxy against \methodname's same-scene score on 148 Scenes and Visym. We observe that camera confidence is competitive for pairwise visual disambiguation but struggles during multi-view visual disambiguation where scene sizes are larger.}
\label{tab:supp_aleatoric_disambiguation_ap}
\small
\setlength{\tabcolsep}{2.5pt}
\begin{tabular}{@{}p{0.47\linewidth}ccc@{}}
\toprule
\multirow{2}{*}{\textbf{Score}} & \multicolumn{2}{c}{\textbf{148 Scenes}} & \textbf{Visym} \\
\cmidrule(lr){2-3} \cmidrule(lr){4-4}
 & Pairwise & Multiview & Pairwise \\
\midrule
$-\log\lambda_{\max}(\boldsymbol{\Sigma}_{\omega\omega})$ & 0.934 & 0.905 & 0.983 \\
$-\log\lambda_{\max}(\boldsymbol{\Sigma}_{tt}/\|\hat{\mathbf{t}}\|_2^2)$ & 0.931 & 0.485 & 0.869 \\
$-\log\det\boldsymbol{\Sigma}$ & 0.936 & 0.912 & 0.985 \\
Same-scene score (\methodname) & 0.944 & 0.976 & 0.994 \\
\bottomrule
\end{tabular}
\end{table}

We evaluate the calibration with Quantile Calibration Error (QCE)~\cite{quantile_calibration_error} on the subset of 148 Scenes ten-view reconstruction samples with GT depth, which enables accurate scene-scale computation. We find that the marginal rotation calibration of our head is $0.06$, the marginal translation calibration is $0.10$, and the full $8\times8$ calibration error is $0.13$.

We did not explore using a LoRA for this calibration due to its negative impact on reconstruction performance as seen later in this appendix (Table~\ref{tab:supp_single_pass_reconstruction_tradeoff}).

\paragraph{Visual disambiguation with camera confidence.}
In Table~\ref{tab:supp_aleatoric_disambiguation_ap}, we evaluate 3 confidence measures based on $\Sigma$. Rotation uncertainty: $-\log\lambda_{\max}(\boldsymbol{\Sigma}_{\omega\omega})$ which represents magnitude of uncertainty about the primary axis of $\Sigma_{\omega\omega}$. Here $\lambda_{\max}$ represents the maximum eigenvalue. Normalized translation uncertainty: $-\log\lambda_{\max}(\boldsymbol{\Sigma}_{tt}/\|\hat{\mathbf{t}}\|_2^2)$ which represents the magnitude of uncertainty about the primary axis of $\Sigma_{tt}$ normalized by its distance to frame 0. Total uncertainty: $-\log\det\boldsymbol{\Sigma}$. 

\begin{figure}[]
    \centering
    \includegraphics[width=\linewidth]{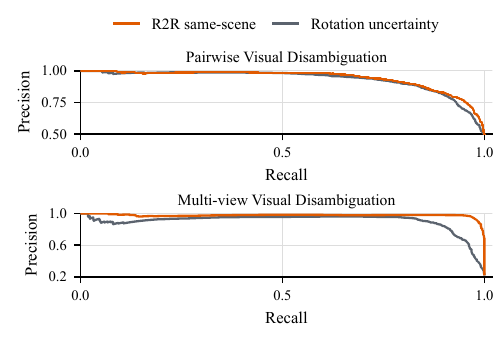}
    \caption{\textbf{Visual disambiguation with rotation uncertainty on 148 Scenes.} We compare rotation uncertainty defined in Section~\ref{subsec:aleatoric_result_discussion} against \methodname's same-scene score.}
    \label{fig:supp_aleatoric_disambiguation_pr}
\end{figure}

Rotation uncertainty and total uncertainty achieve similar AP across these evaluations, with total uncertainty slightly higher in each setting. We focus the subsequent precision-recall and qualitative analysis on rotation uncertainty because it provides a directly interpretable measure of angular uncertainty without combining field-of-view, translation, and rotation errors. Camera-confidence scores, particularly normalized translation uncertainty, struggle with multi-view visual disambiguation and remain less effective than \methodname's learned same-scene score. We believe this is primarily due to camera pose estimation accuracy degrading with distance to frame 0, which multi-view visual disambiguation must handle. \methodname's same-scene score is trained explicitly to ignore this.
Fig.~\ref{fig:supp_aleatoric_disambiguation_pr} shows the precision-recall curves for both disambiguation tasks.

\begin{figure}[]
    \centering
    \includegraphics[width=\linewidth]{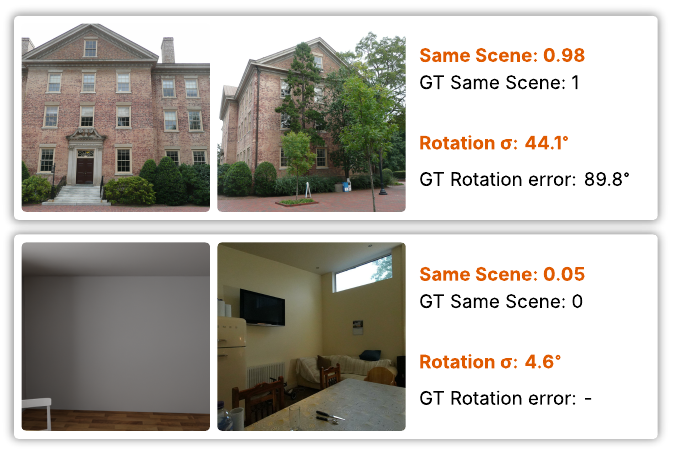}
    \caption{\textbf{Camera confidence and same-scene scores.} Camera confidence and same-scene scores provide complementary signals when trying to reject outlier frames.}
    \label{fig:supp_aleatoric_disambiguation_qualitative}
\end{figure}

\paragraph{Complementary signals.}
Fig.~\ref{fig:supp_aleatoric_disambiguation_qualitative} shows two cases where our same-scene score can differ significantly from rotation uncertainty. It is entirely possible and correct that two photos may be the same scene while our predicted camera poses are highly uncertain. Our same-scene classifier still correctly classifies in these scenarios while camera confidence is low.

Conversely, in negative scenes, our model's rotation uncertainty may be very low and our same-scene score correctly low.
In some cases, the low pose uncertainty may be due to the network learning general geometric cues, such as walls joining at right angles.

These examples illustrate that scene membership and pose certainty capture different properties; evaluating their joint use is left to future work.
\begin{figure*}[]
\centering
\includegraphics[width=\textwidth]{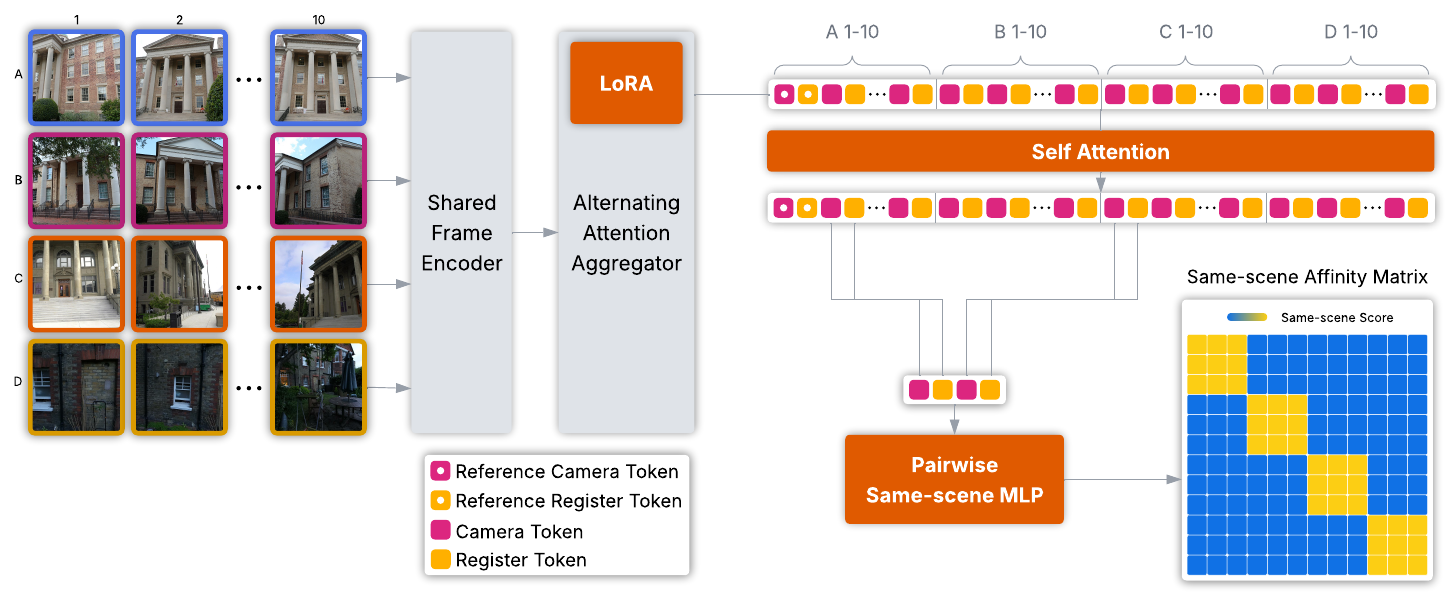}
\caption{\textbf{Relative same-scene classifier architecture.} Our relative same-scene classifier is trained with a LoRA and frozen backbone. We decode directional pairwise same-scene scores by concatenating the camera and register tokens from corresponding cameras and comparing them with a small MLP. We use this to decode a full same-scene affinity matrix from which we can extract connected components for scene clustering in a single pass. Orange blocks are trained.}
\label{fig:supp_single_pass_relative_classifier_architecture}
\end{figure*}

\section{Single-pass Clustering with Relative Same-scene Classifier}
\label{sec:supp_single_pass_relative_classifier}

A key limitation of \methodname is its dependence on frame 0. \methodname is particularly good at outlier frame rejection, but it has no ability to determine how many other scenes there are in a single pass. For the Scene Clustering task (Table~\ref{tab:disambiguation}), we work around this by running \methodname N times with each frame acting as the reference frame one time, producing an asymmetric same-scene affinity matrix from which we can compute clusters. This results in high runtime for the clustering task.

We investigate whether our pretrained backbone is suitable for a relative same-scene classifier which can produce a full same-scene affinity matrix in a single pass. Our head's architecture is shown in Fig.~\ref{fig:supp_single_pass_relative_classifier_architecture}. The primary difference with \methodname's same-scene classifier is the final pairwise same-scene MLP which is evaluated on a pair of camera and register tokens.

\paragraph{Adaptation and clustering results.}
\begin{table}[]
\centering
\caption{\textbf{Relative same-scene classifier clustering comparison.} We compare the relative same-scene classifier on the task of scene clustering on both IMC 2025 and 148 Scenes. Reported runtimes are the average per case runtime.}
\label{tab:supp_single_pass_clustering_ami}
\small
\setlength{\tabcolsep}{3pt}
\begin{tabular}{@{}p{0.44\linewidth}ccc@{}}
\toprule
\multirow{2}{*}{\textbf{Method}} & \textbf{IMC 2025} & \multicolumn{2}{c}{\textbf{148 Scenes}} \\
\cmidrule(lr){2-2} \cmidrule(lr){3-4}
 & AMI & AMI & Runtime (s) \\
\midrule
\methodname (pairwise) & 0.778 & 0.849 & 85 \\
\methodname (multi-view) & 0.804 & 0.921 & 74 \\
Relative same-scene classifier & 0.758 & 0.888 & 2.1 \\
\bottomrule
\end{tabular}
\end{table}

We post-train the relative same-scene classifier on Structured3D (S3D)~\cite{Structured3D}, MegaScenes~\cite{tung2024megascenes}, Mapillary Planet-Scale Depth (MPSD)~\cite{LpezAntequera2020MapillaryPD}, and an internal egocentric dataset, using mixed-scene sampling with up to four scenes per sequence. The reported configuration uses a rank-$128$ LoRA adapter, compared with rank $8$ for the reference-conditioned same-scene classifier.

On 148 Scenes, the relative same-scene classifier achieves a mean AMI of 0.888 with an average runtime of 2.1 seconds per case, approximately 35 times faster than reference-conditioned multi-view clustering (74 seconds; Table~\ref{tab:supp_single_pass_clustering_ami}). Its mean AMI on IMC~2025 is 0.758.

In Figs.~\ref{fig:supp_affinity_pairwise},~\ref{fig:supp_affinity_multiview}, and~\ref{fig:supp_affinity_relative_head}, we show the predicted affinity matrices from \methodname with all heads (multi-view, pairwise, and relative same-scene).
We observe that, when it gets the answer correct, the relative same-scene classifier produces a stronger separation between cross-scene scores, but it also incorrectly collapses some clusters.

\paragraph{Reconstruction trade-off.}
\begin{table}[]
\centering
\caption{\textbf{Reconstruction under same-scene adaptation.} We compare ten-view reconstruction of the pretrained backbone, the rank-$8$ \methodname head, and the reported rank-$128$ relative same-scene classifier. The relative same-scene classifier configuration has substantially lower accuracy.}
\label{tab:supp_single_pass_reconstruction_tradeoff}
\small
\setlength{\tabcolsep}{3pt}
\begin{tabular}{@{}lcccc@{}}
\toprule
Method & LoRA & \shortstack{Active\\LoRA rank} & \shortstack{Macro\\AUC@$3^\circ$} & \shortstack{Macro\\AUC@$30^\circ$} \\
\midrule
Pretrained backbone & Off & -- & 44.8 & 80.5 \\
\methodname head & On & 8 & 38.1 & 76.8 \\
\shortstack[l]{Relative same-scene\\classifier} & On & 128 & 4.8 & 50.5 \\
\bottomrule
\end{tabular}
\end{table}

With LoRA enabled, the relative adaptation substantially degrades feed-forward reconstruction (Table~\ref{tab:supp_single_pass_reconstruction_tradeoff}). We compare it with the pretrained backbone in \methodname's reconstruction mode, where LoRA is disabled, and with \methodname's rank-$8$ adapter enabled. The accuracy drop accompanies changes in data volume, adapter rank, and training duration.

\paragraph{Interpretation and future work.}
We hypothesize a mismatch with pretraining: the backbone reconstructs in frame $0$'s coordinate system and uses a special reference-frame token, favoring reference-conditioned features rather than arbitrary pair-relative decoding. A relative backbone architecture pretrained with a multi-scene reconstruction objective could develop more suitable zero-shot features and recover the data-efficient post-training we see in \methodname. We reserve this direction for future work.
\begin{table*}[t]
\centering
\scriptsize
\setlength{\tabcolsep}{3pt}
\resizebox{\textwidth}{!}{%
\begin{tabular}{lc cccccccccccc c}
\toprule
Model & $t$ & \rotatebox{75}{ETs} & \rotatebox{75}{amy\_gardens} & \rotatebox{75}{fbk\_vineyard} & \rotatebox{75}{heritage} & \rotatebox{75}{theater/church} & \rotatebox{75}{dioscuri} & \rotatebox{75}{lizard\_pond} & \rotatebox{75}{brandenburg} & \rotatebox{75}{piazza} & \rotatebox{75}{sacrecoeur} & \rotatebox{75}{stpeters} & \rotatebox{75}{stairs} & Mean \\
\midrule
MegaLoc & 0.262 & \best{1.000} & \best{1.000} & 0.000 & 0.664 & \second{0.957} & 0.765 & 0.615 & \best{0.989} & \second{0.976} & \best{1.000} & \best{1.000} & 0.006 & 0.748 \\
\midrule
XDG (DG + Visym) & 0.8916 & \best{1.000} & 0.000 & \third{0.301} & 0.630 & 0.768 & 0.603 & 0.401 & 0.954 & \best{1.000} & \second{0.989} & \best{1.000} & 0.318 & 0.664 \\
DG++ (DG) & 0.9137 & \best{1.000} & 0.000 & \second{0.849} & 0.758 & 0.640 & 0.631 & 0.321 & \third{0.964} & \best{1.000} & \second{0.989} & \best{1.000} & 0.097 & 0.688 \\
DG++ (DG + Visym) & 0.8965 & \best{1.000} & 0.000 & \second{0.849} & 0.766 & 0.619 & 0.618 & 0.281 & \third{0.964} & \best{1.000} & \second{0.989} & \best{1.000} & 0.189 & 0.690 \\
FlexGlue & 0.9914 & \best{1.000} & 0.000 & \best{1.000} & \best{0.878} & \third{0.951} & \third{0.794} & \best{0.742} & \second{0.975} & \best{1.000} & \second{0.989} & \best{1.000} & \best{1.000} & \best{0.861} \\
\midrule
DG++ (S3D) & 0.9978 & \best{1.000} & \best{1.000} & 0.000 & 0.826 & \third{0.951} & \second{0.795} & 0.465 & \best{0.989} & \best{1.000} & \best{1.000} & 0.000 & \third{0.443} & 0.706 \\
XDG (S3D) & 0.9638 & \best{1.000} & \best{1.000} & 0.000 & 0.836 & \best{1.000} & 0.665 & 0.495 & \best{0.989} & \best{1.000} & \best{1.000} & \best{1.000} & 0.000 & 0.749 \\
\midrule
\methodname (ours) & 0.9205 & \best{1.000} & \best{1.000} & 0.000 & \second{0.870} & \best{1.000} & \third{0.794} & \second{0.684} & \best{0.989} & \best{1.000} & \best{1.000} & \best{1.000} & 0.000 & \third{0.778} \\
\quad - multi-view & 0.8699 & \second{0.914} & \best{1.000} & 0.000 & 0.812 & \best{1.000} & 0.736 & \third{0.655} & \best{0.989} & \best{1.000} & \third{0.968} & \best{1.000} & \second{0.575} & \second{0.804} \\
\quad - \shortstack[l]{relative same-scene\\classifier} & 0.8945 & \best{1.000} & \best{1.000} & 0.000 & \third{0.863} & \best{1.000} & \best{0.843} & 0.403 & \best{0.989} & \best{1.000} & \best{1.000} & \best{1.000} & 0.000 & 0.758 \\
\bottomrule
\end{tabular}}
\caption{Per-case AMI breakdown on IMC~2025. Every method clusters with connected components on affinity scores at its own AMI-maximizing threshold $t$. Among methods trained on S3D, \methodname with multi-view clustering achieves the highest mean AMI, 7\% above the strongest baseline (XDG trained on S3D).
\besttext{Best}, \secondtext{second~best}, and \thirdtext{third~best} results are highlighted.
}
\label{tab:imc_supp_per_case}
\end{table*}

\section{IMC 2025 AMI Results}

For each method, we evaluate $3{,}000$ candidate thresholds $t \in [0, 1]$ and report the threshold that maximizes mean AMI across the evaluated IMC datasets. Each candidate threshold is applied globally, rather than selected separately for each dataset.

In Table~\ref{tab:imc_supp_per_case}, we provide a per-case AMI breakdown to help understand the differences between methods evaluated. Among \methodname variants, multi-view context gives the highest mean AMI, but its gains are not uniform across datasets. It improves clustering on stairs while reducing AMI on ETs relative to pairwise inference. All three \methodname variants have zero AMI on fbk\_vineyard, indicating that the aggregate improvement does not resolve every challenging case.

\onecolumn
\section{Affinity Matrices}
\label{sec:supp_affinity_matrices}

\begingroup
\captionsetup{font=footnotesize,skip=3pt}
\setlength{\parskip}{0pt}
\noindent\begin{minipage}{\linewidth}
\centering
\begingroup
\setlength{\tabcolsep}{0.01\linewidth}
\begin{tabular}{@{}cccccc@{}}
\begin{minipage}{0.14\linewidth}{\centering\scriptsize ETs\\ \includegraphics[width=\linewidth]{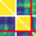}}\end{minipage} &
\begin{minipage}{0.14\linewidth}{\centering\scriptsize amy\_gardens\\ \includegraphics[width=\linewidth]{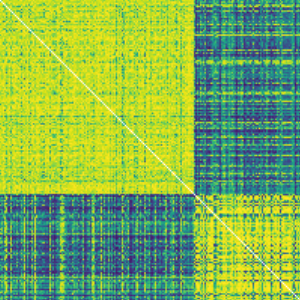}}\end{minipage} &
\begin{minipage}{0.14\linewidth}{\centering\scriptsize fbk\_vineyard\\ \includegraphics[width=\linewidth]{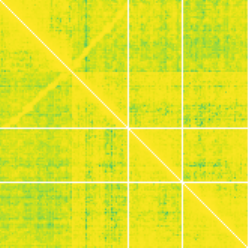}}\end{minipage} &
\begin{minipage}{0.14\linewidth}{\centering\scriptsize heritage\\ \includegraphics[width=\linewidth]{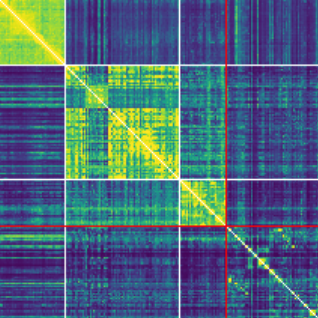}}\end{minipage} &
\begin{minipage}{0.14\linewidth}{\centering\scriptsize theater/church\\ \includegraphics[width=\linewidth]{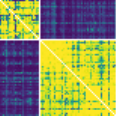}}\end{minipage} &
\begin{minipage}{0.14\linewidth}{\centering\scriptsize dioscuri\\ \includegraphics[width=\linewidth]{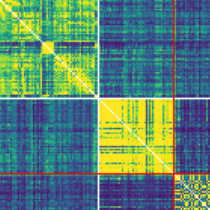}}\end{minipage} \\
\begin{minipage}{0.14\linewidth}{\centering\scriptsize lizard\_pond\\ \includegraphics[width=\linewidth]{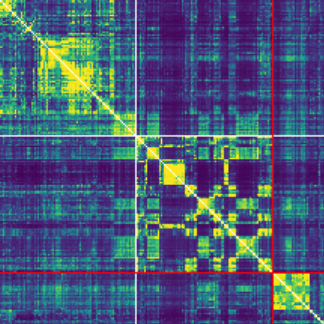}}\end{minipage} &
\begin{minipage}{0.14\linewidth}{\centering\scriptsize brandenburg\\ \includegraphics[width=\linewidth]{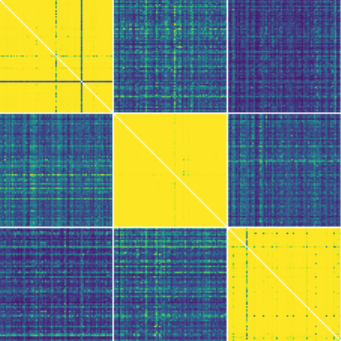}}\end{minipage} &
\begin{minipage}{0.14\linewidth}{\centering\scriptsize piazza\\ \includegraphics[width=\linewidth]{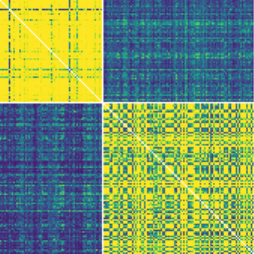}}\end{minipage} &
\begin{minipage}{0.14\linewidth}{\centering\scriptsize sacrecoeur\\ \includegraphics[width=\linewidth]{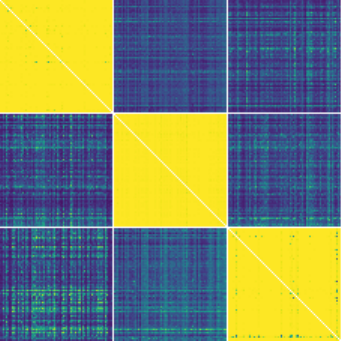}}\end{minipage} &
\begin{minipage}{0.14\linewidth}{\centering\scriptsize stpeters\\ \includegraphics[width=\linewidth]{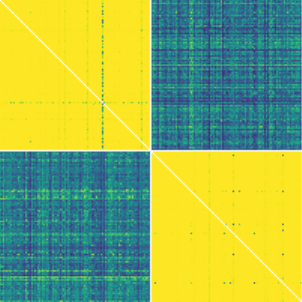}}\end{minipage} &
\begin{minipage}{0.14\linewidth}{\centering\scriptsize stairs\\ \includegraphics[width=\linewidth]{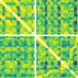}}\end{minipage} \\
\end{tabular}
\captionof{figure}{\textbf{Pairwise affinity matrices} for our method, one image per row/column.
Each matrix element $(i, j)$ is computed by running our network with image $i$ as the reference and image $j$ as a second input.
Colors range from blue (affinity=0) to yellow (affinity=1).
GT scene divisions are separated by white lines, and distractor images (if any) are grouped in the bottom right, separated by red lines.}
\label{fig:supp_affinity_pairwise}
\endgroup
\end{minipage}

\par\vspace{4pt}
\noindent\begin{minipage}{\linewidth}
\centering
\begingroup
\setlength{\tabcolsep}{0.01\linewidth}
\begin{tabular}{@{}cccccc@{}}
\begin{minipage}{0.14\linewidth}{\centering\scriptsize ETs\\ \includegraphics[width=\linewidth]{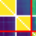}}\end{minipage} &
\begin{minipage}{0.14\linewidth}{\centering\scriptsize amy\_gardens\\ \includegraphics[width=\linewidth]{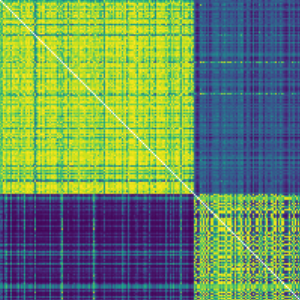}}\end{minipage} &
\begin{minipage}{0.14\linewidth}{\centering\scriptsize fbk\_vineyard\\ \includegraphics[width=\linewidth]{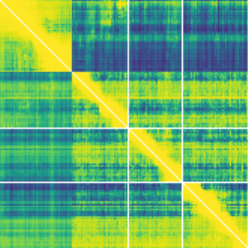}}\end{minipage} &
\begin{minipage}{0.14\linewidth}{\centering\scriptsize heritage\\ \includegraphics[width=\linewidth]{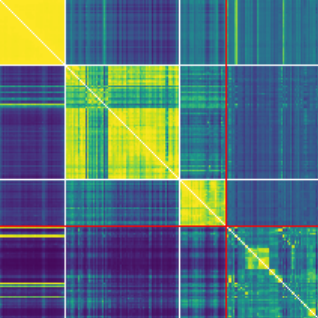}}\end{minipage} &
\begin{minipage}{0.14\linewidth}{\centering\scriptsize theater/church\\ \includegraphics[width=\linewidth]{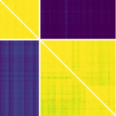}}\end{minipage} &
\begin{minipage}{0.14\linewidth}{\centering\scriptsize dioscuri\\ \includegraphics[width=\linewidth]{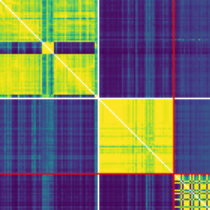}}\end{minipage} \\
\begin{minipage}{0.14\linewidth}{\centering\scriptsize lizard\_pond\\ \includegraphics[width=\linewidth]{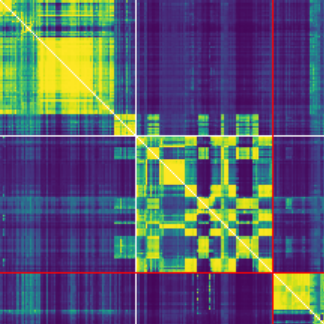}}\end{minipage} &
\begin{minipage}{0.14\linewidth}{\centering\scriptsize brandenburg\\ \includegraphics[width=\linewidth]{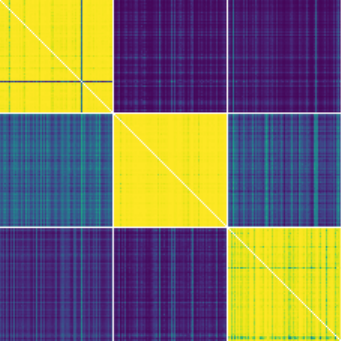}}\end{minipage} &
\begin{minipage}{0.14\linewidth}{\centering\scriptsize piazza\\ \includegraphics[width=\linewidth]{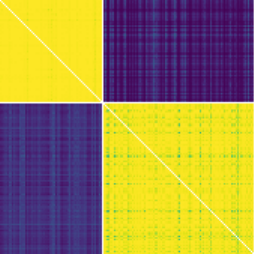}}\end{minipage} &
\begin{minipage}{0.14\linewidth}{\centering\scriptsize sacrecoeur\\ \includegraphics[width=\linewidth]{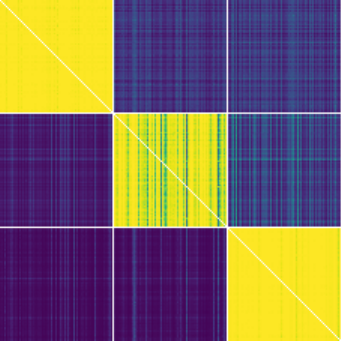}}\end{minipage} &
\begin{minipage}{0.14\linewidth}{\centering\scriptsize stpeters\\ \includegraphics[width=\linewidth]{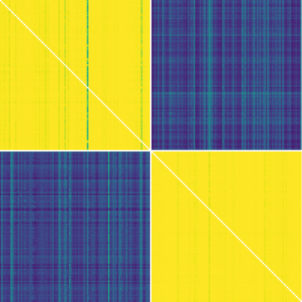}}\end{minipage} &
\begin{minipage}{0.14\linewidth}{\centering\scriptsize stairs\\ \includegraphics[width=\linewidth]{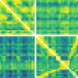}}\end{minipage} \\
\end{tabular}
\captionof{figure}{\textbf{Multi-view affinity matrices} for our method, one image per row/column.
Each row is computed using all $N$ images as input to our network, with the row's associated image being used as the reference image.
Colors range from blue (affinity=0) to yellow (affinity=1).
GT scene divisions are separated by white lines, and distractor images (if any) are grouped in the bottom right, separated by red lines.}
\label{fig:supp_affinity_multiview}
\endgroup
\end{minipage}

\par\vspace{4pt}
\noindent\begin{minipage}{\linewidth}
\centering
\begingroup
\setlength{\tabcolsep}{0.01\linewidth}
\begin{tabular}{@{}cccccc@{}}
\begin{minipage}{0.14\linewidth}{\centering\scriptsize ETs\\ \includegraphics[width=\linewidth]{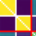}}\end{minipage} &
\begin{minipage}{0.14\linewidth}{\centering\scriptsize amy\_gardens\\ \includegraphics[width=\linewidth]{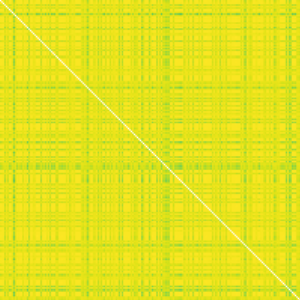}}\end{minipage} &
\begin{minipage}{0.14\linewidth}{\centering\scriptsize fbk\_vineyard\\ \includegraphics[width=\linewidth]{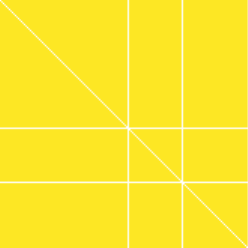}}\end{minipage} &
\begin{minipage}{0.14\linewidth}{\centering\scriptsize heritage\\ \includegraphics[width=\linewidth]{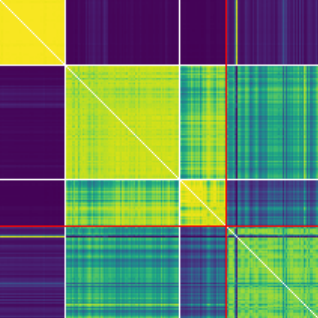}}\end{minipage} &
\begin{minipage}{0.14\linewidth}{\centering\scriptsize theater/church\\ \includegraphics[width=\linewidth]{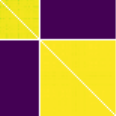}}\end{minipage} &
\begin{minipage}{0.14\linewidth}{\centering\scriptsize dioscuri\\ \includegraphics[width=\linewidth]{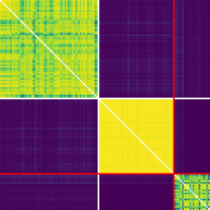}}\end{minipage} \\
\begin{minipage}{0.14\linewidth}{\centering\scriptsize lizard\_pond\\ \includegraphics[width=\linewidth]{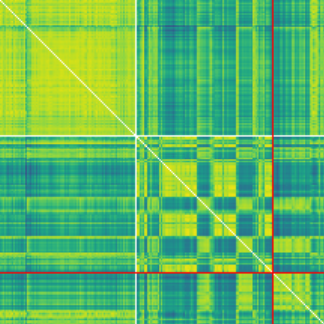}}\end{minipage} &
\begin{minipage}{0.14\linewidth}{\centering\scriptsize brandenburg\\ \includegraphics[width=\linewidth]{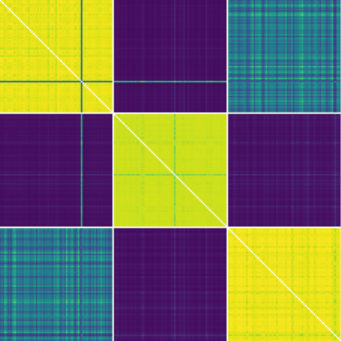}}\end{minipage} &
\begin{minipage}{0.14\linewidth}{\centering\scriptsize piazza\\ \includegraphics[width=\linewidth]{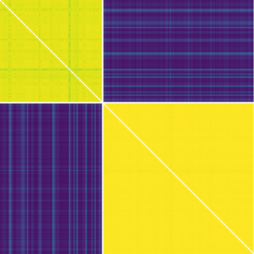}}\end{minipage} &
\begin{minipage}{0.14\linewidth}{\centering\scriptsize sacrecoeur\\ \includegraphics[width=\linewidth]{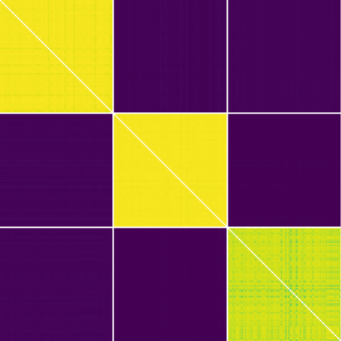}}\end{minipage} &
\begin{minipage}{0.14\linewidth}{\centering\scriptsize stpeters\\ \includegraphics[width=\linewidth]{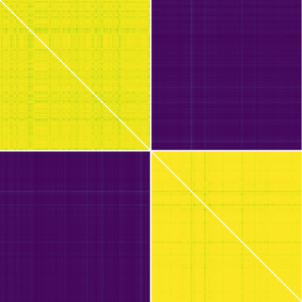}}\end{minipage} &
\begin{minipage}{0.14\linewidth}{\centering\scriptsize stairs\\ \includegraphics[width=\linewidth]{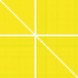}}\end{minipage} \\
\end{tabular}
\captionof{figure}{\textbf{Relative same-scene classifier affinity matrices}, one image per row/column. All frame-pair affinities are decoded from one full forward pass over the case images in file order, without order averaging (mean AMI $0.758$). Colors range from blue (affinity=0) to yellow (affinity=1). GT scene divisions are separated by white lines; distractor images, when present, are grouped at the bottom right behind red lines.}
\label{fig:supp_affinity_relative_head}
\endgroup
\end{minipage}
\par\vspace{4pt}
\noindent\begin{minipage}{\linewidth}
\centering
\begingroup
\setlength{\tabcolsep}{0.01\linewidth}
\begin{tabular}{@{}cccccc@{}}
\begin{minipage}{0.14\linewidth}{\centering\scriptsize ETs\\ \includegraphics[width=\linewidth]{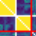}}\end{minipage} &
\begin{minipage}{0.14\linewidth}{\centering\scriptsize amy\_gardens\\ \includegraphics[width=\linewidth]{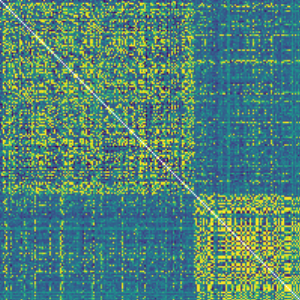}}\end{minipage} &
\begin{minipage}{0.14\linewidth}{\centering\scriptsize fbk\_vineyard\\ \includegraphics[width=\linewidth]{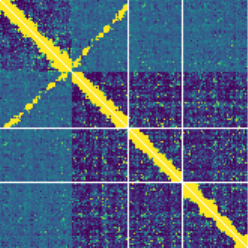}}\end{minipage} &
\begin{minipage}{0.14\linewidth}{\centering\scriptsize heritage\\ \includegraphics[width=\linewidth]{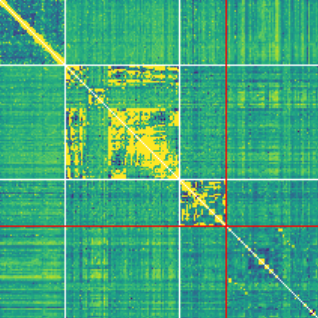}}\end{minipage} &
\begin{minipage}{0.14\linewidth}{\centering\scriptsize theater/church\\ \includegraphics[width=\linewidth]{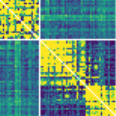}}\end{minipage} &
\begin{minipage}{0.14\linewidth}{\centering\scriptsize dioscuri\\ \includegraphics[width=\linewidth]{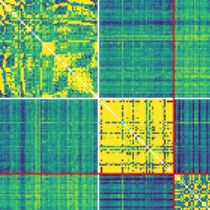}}\end{minipage} \\
\begin{minipage}{0.14\linewidth}{\centering\scriptsize lizard\_pond\\ \includegraphics[width=\linewidth]{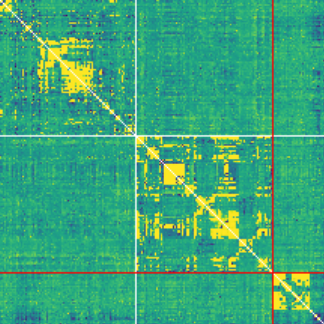}}\end{minipage} &
\begin{minipage}{0.14\linewidth}{\centering\scriptsize brandenburg\\ \includegraphics[width=\linewidth]{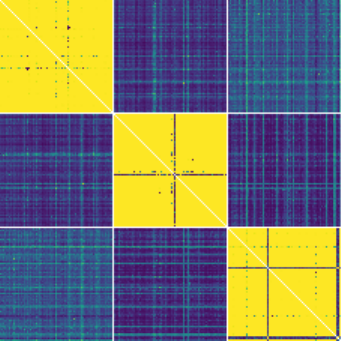}}\end{minipage} &
\begin{minipage}{0.14\linewidth}{\centering\scriptsize piazza\\ \includegraphics[width=\linewidth]{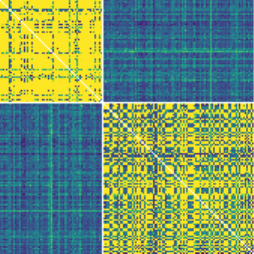}}\end{minipage} &
\begin{minipage}{0.14\linewidth}{\centering\scriptsize sacrecoeur\\ \includegraphics[width=\linewidth]{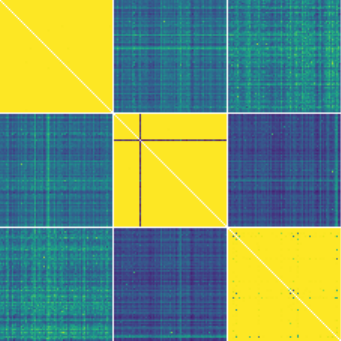}}\end{minipage} &
\begin{minipage}{0.14\linewidth}{\centering\scriptsize stpeters\\ \includegraphics[width=\linewidth]{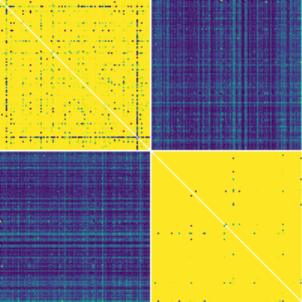}}\end{minipage} &
\begin{minipage}{0.14\linewidth}{\centering\scriptsize stairs\\ \includegraphics[width=\linewidth]{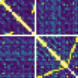}}\end{minipage} \\
\end{tabular}
\captionof{figure}{\textbf{FlexGlue affinity matrices}, one image per row/column.
Each matrix element $(i, j)$ is FlexGlue's same-scene score for images $i$ and $j$.
Colors range from blue (affinity=0) to yellow (affinity=1).
GT scene divisions are separated by white lines, and distractor images (if any) are grouped in the bottom right, separated by red lines.
FlexGlue gives high scores to few pairs. On stairs and fbk\_vineyard, enough same-scene pairs pass its threshold to connect each scene and no cross-scene pair does (AMI $1.000$); amy\_gardens, a single scene, is split (AMI $0.000$).}
\label{fig:supp_affinity_flexglue}
\endgroup
\end{minipage}

\par
\endgroup

\twocolumn

{
    \small
    \bibliographystyle{ieeenat_fullname}
    \bibliography{main}
}

\end{document}